\documentclass[letterpaper]{article}
\usepackage[preprint]{aaai2027}
\usepackage[hyphens]{url}
\usepackage{graphicx}
\usepackage{natbib}
\usepackage{caption}
\usepackage{booktabs}
\usepackage{algorithm}
\usepackage{algorithmic}
\usepackage{xspace}
\newcommand{\method}{\mbox{\textsc{RetroGraft}}\xspace}
\newcommand{\sr}{SR\xspace}

\title{Verifier-Guided Multi-Scale Repair for LLM-Based Retrosynthesis Planning}
\author{
    Chang Liao\textsuperscript{\rm 1},
    Yiping Ke\textsuperscript{\rm 1}\corresponding,
    Ying Wei\textsuperscript{\rm 2}\corresponding
}
\affiliations{
    \textsuperscript{\rm 1}College of Computing and Data Science, Nanyang Technological University, Singapore\\
    \textsuperscript{\rm 2}College of Computer Science and Technology, Zhejiang University, China\\
    chang019@e.ntu.edu.sg, ypke@ntu.edu.sg, ying.wei@zju.edu.cn
}

\begin{document}
\maketitle

\begin{abstract}
Multistep retrosynthesis planning seeks feasible synthesis routes from target molecules to commercially available starting materials.
Direct route generation with general-purpose large language models (LLMs) remains challenging because limited chemical grounding yields impractical reactions or unresolved non-stock leaves.
Executable verification separates reaction failures from stock-completion failures: repairing an ungrounded reaction can alter downstream intermediates, whereas each non-stock leaf in a reaction-grounded (template-verified) route defines a localized completion target.
\method operationalizes this distinction as a budgeted, verifier-gated multi-scale repair policy over one current route.
It first uses verifier feedback for bounded complete-route revision, allowing reactions and intermediates to change jointly; at budget expiry, routes with reaction failures stop, whereas reaction-grounded routes recursively complete non-stock leaves, graft verified subroutes, and recheck the full route.
Under a controlled Hard190 comparison (same generator, verifier, stock, and 2M-token cap), \method reaches 88.4\% success at lower per-target cost than LLM-Syn-Planner (40.0\%) and AOT* (58.4\%).
Across four benchmarks, three-run averages are at least 88.4\%, while bounded scaling reaches 94.2\% on Hard190 and 99.0\% on Pistachio-hard, the highest rates among evaluated methods.
ChemCensor also favors \method over two LLM-planner baselines on matched targets, and a blinded three-way LLM judge prefers \method in 57.4\% of decisive cases.
\end{abstract}

\begin{links}
  \link{Code}{https://github.com/ScottLiao920/RetroGraft}
\end{links}

\makeatletter
\let\rg@orig@label\label
\renewcommand{\label}[1]{\rg@orig@label{#1}\rg@orig@label{main-#1}}
\makeatother

\section{Introduction}

Large language models (LLMs) are increasingly used as planners because they can generate long-horizon solutions across reasoning, interactive decision making, and embodied control \citep{react,treeofthoughts,rap,planandsolve,lats,voyager}.
Yet a plausible sequence is not necessarily an executable plan: on classical planning domains, LLM-generated plans often violate action constraints or fail to reach the goal \citep{llmplanningabilities}.
In domains with branching dependencies and domain-specific constraints, every action must be valid and every resulting subgoal must eventually be solved.
Multistep retrosynthesis planning is a demanding instance of this problem: it seeks a tree of chemically realizable reactions that connects a target molecule to purchasable starting materials, a central task in computer-aided synthesis \citep{coreywipke1969,caspCorey,mcts_retro,retrostar}.

\begin{figure}[t]
    \centering
    \includegraphics[width=0.80\columnwidth]{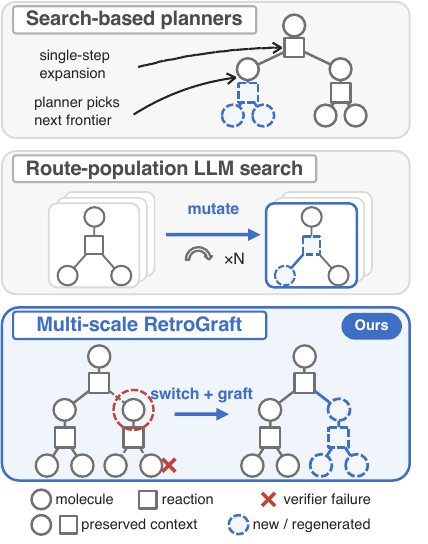}
    \caption{Planning paradigms by generation unit. Search expands frontier molecules, route-population LLM planners evolve complete routes, and \method revises one route before locally completing residual non-stock leaves.}
    \label{fig:paradigms}
\end{figure}

Established retrosynthesis planners separate action generation from plan search.
A learned single-step model \citep{neuralsym,localretro,graph2edits,retrobridge} serves as a domain-specific transition model by proposing candidate disconnections, while a planner such as Retro* \citep{retrostar} or Monte Carlo tree search (MCTS) \citep{mcts_retro} selects frontier molecules and assembles the proposals into an AND-OR tree.
This paradigm (top panel of Figure~\ref{fig:paradigms}) supplies a chemistry-specific proposal at each expansion, but difficult targets can require hundreds of calls to the single-step model \citep{retrostarplus,pdvn,retrograph}.

Direct route generators instead produce an entire synthesis tree rather than expanding one frontier at a time (middle panel of Figure~\ref{fig:paradigms}) \citep{directmultistep,llmsynplanner}.
Because general-purpose LLMs lag chemistry-specialized models on reaction prediction \citep{chemllmbench}, their routes require executable verification.
LLM-Syn-Planner \citep{llmsynplanner} evolves route populations via verifier-guided mutation and AOT* \citep{aotstar} maps LLM pathways onto an AND-OR tree, yet both freeze verified steps and repair only from a failing node onward.

In a reaction-grounded (template-verified) route, however, an unresolved non-stock leaf often stems from an unsuitable upstream disconnection rather than a local leaf omission; freezing verified ancestors too early traps repair in dead ends.
We introduce \method, a budgeted, verifier-gated multi-scale repair policy over one current route.
Complete-route revision preserves global flexibility within budget, allowing verified steps to change when downstream leaves resist resolution.
At budget expiry, acceptance stops early, reaction failures terminate, and reaction-grounded routes with non-stock leaves enter recursive leaf completion, grafting only verified subroutes.

Our main contributions are:
\begin{itemize}
    \item \textbf{Verifier-gated multi-scale repair.} We formulate a budgeted policy that resolves 80.2\% of grounded, stock-incomplete states via complete-route revision before gating local leaf grafting, requiring a median of four LLM calls per solved Hard190 route.
    \item \textbf{Effectiveness and LLM-planner efficiency.} Under identical generator, verifier, stock, and 2M-token cap on Hard190, \method reaches 88.4\% success at \$0.0481/target across all targets, surpassing LLM-Syn-Planner (LSP; 40.0\%, \$0.2156) and AOT* (58.4\%, \$0.1001). Three-run averages exceed 88.4\% on all four benchmarks, and bounded scaling reaches 94.2\% on Hard190 and 99.0\% on Pistachio-hard, the highest among evaluated methods.
    \item \textbf{Route quality among LLM planners.} ChemCensor \citep{chemcensor} favors \method over both evaluated LLM baselines (2.39 vs. 0.82 on 81.6\% of shared targets against LSP; 3.11 vs. 2.95 over one-shot RAG), and blinded multi-judge evaluation prefers \method over Retro* and literature routes (57.4\% of decisive cases).
\end{itemize}
\section{Related Work}

\subsubsection{Search with Single-Step Models.}
Most multistep planners alternate single-step precursor prediction with explicit AND-OR search: Retro* \citep{retrostar}, MCTS \citep{mcts_retro}, and extensions improving values, policies, or graph search \citep{retrostarplus,pdvn,retrograph}.
Single-step models span template classifiers \citep{neuralsym}, graph-edit/local-reactivity methods \citep{localretro,graph2edits,editretro}, and bridge, flow-matching, or GFlowNet generators \citep{retrobridge,retrosynflow,retrogfn}; Syntheseus standardizes their planner evaluation \citep{syntheseus}.
This factorization keeps proposals local, but complex targets can require hundreds of model calls.

\subsubsection{Route-Level and LLM-Based Planning.}
Beyond single-step prediction, FusionRetro conditions on route context \citep{fusionretro}, DirectMultiStep emits complete routes in one pass \citep{directmultistep}, and InterRetro trains a route-level MDP policy under a different stock and protocol \citep{interretro}.
LLMs also serve as tool-using agents \citep{chemcrow,coscientist} and retrosynthesis models \citep{chemreasoning,retrodfmr,retroexpert,deepretro}.
For multistep search, RetrOrchestrator selects frontiers and single-step models with an LLM \citep{retrorchestrator}; LLM-Syn-Planner evolves route populations via mutation \citep{llmsynplanner}; and AOT* maps LLM pathways onto an AND-OR tree for UCB-guided expansion \citep{aotstar}.
Both LLM-Syn-Planner and AOT* keep verified upstream steps fixed and repair from failing nodes onward, whereas \method transitions from global complete-route revision (able to revise verified ancestors) to local leaf grafting.

\subsubsection{Verifier-Guided Generation and Plan Repair.}
LLM-Modulo frameworks pair LLMs with external verifiers \citep{llmmodulo}, and iterative feedback underpins self-refinement and code debugging \citep{selfrefine,reflexion,codet,selfdebug}, while classical plan repair preserves stable structure \citep{planstability}.
Together, these motivate preserving valid context and using verifier state at budget expiry to narrow repair from full routes to residual leaves.
\section{Method}

\subsection{Problem Setup}
Given a target molecule $m$, multistep retrosynthesis planning seeks a complete route $T$ that decomposes $m$ into purchasable building blocks.
Following Retro* \citep{retrostar}, $T$ is an AND-OR tree rooted at $m$: molecule nodes (OR) alternate with reaction nodes (AND), and each product--reactant step $(p,R)$ creates reactant branches that must all be solved.
The LLM reads and emits $T$ as a JavaScript Object Notation (JSON) tree whose molecule nodes store Simplified Molecular Input Line Entry System (SMILES) strings; each internal molecule and its precursor children implicitly encode one reaction.

For the initial prompt, \method retrieves up to five complete library routes whose targets are closest to $m$ by Tanimoto similarity between radius-2 Morgan fingerprints \citep{llmsynplanner}.
These routes are serialized as in-context demonstrations for retrieval-augmented generation (RAG).

\begin{figure*}[t]
\centering
\includegraphics[width=1.00\textwidth]{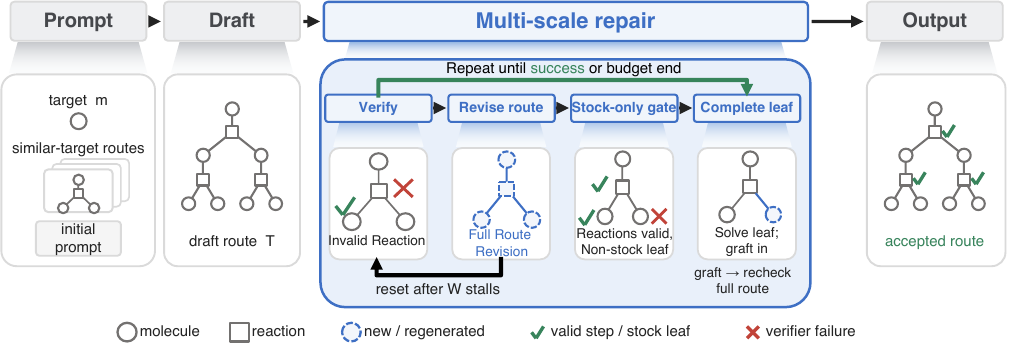}
\caption{End-to-end \method workflow. Similar-target route demonstrations construct the initial prompt, and complete-route revision repeats under a top-level budget. At budget end, a reaction failure blocks leaf completion; otherwise, leaf subroutes are grafted and the full route is rechecked. The stock-only label denotes acceptance-eligible post-gate routes because structural errors still fail final verification.}
\label{fig:method}
\end{figure*}

\method maintains one current route and uses the same LLM at both repair scales; Figure~\ref{fig:method} traces the workflow.

\subsection{Design Rationale: Preserving Verified Context}
A rejected route identifies what failed, but not necessarily the best boundary from which to regenerate.
Even when an internal reaction $A \to B + I$ passes template verification, the intermediate $I$ can be a synthetic dead end; subtree repair rooted at $I$ cannot fix this upstream choice, whereas complete-route revision can replace that step with $A \to B + J$, retaining branch $B$ while switching to an accessible precursor $J$.
We therefore retain route-level freedom while revision calls remain.

Once every existing reaction is grounded and only non-stock leaves remain after budget $B$ expires, completing a leaf is a monotone extension: a verified subroute rooted at the same molecule adds reactions without altering grounded ancestors.
Thus, the budget determines when route-level exploration stops, while the verifier state determines whether the remaining context supports local completion or the attempt must fail.

\subsection{Executable Verifier and Repair Policy}
Given route $T$ for target $m$, the executable verifier $V(T,m)$ canonicalizes its SMILES strings and rejects malformed trees or disconnected steps.
It tests reactions against our frozen dictionary of United States Patent and Trademark Office (USPTO)-derived templates using the procedure from LLM-Syn-Planner \citep{llmsynplanner}, and checks each leaf against the eMolecules catalog.
It accepts only when all checks pass; otherwise, it reports structural errors, failed reactions, and non-stock leaves.
The verifier is both the final acceptance predicate and the repair control state: reaction failures gate the context-preserving leaf transition, while non-stock leaves identify its residual targets.
Let $\mathcal{F}_r(T)$ denote the reported reaction failures, $\mathcal{L}_{ns}(T)$ the non-stock leaves, $b$ the remaining top-level revision calls, and $d$ the remaining recursion depth.
The repair policy is
\begin{equation}
\pi(T,b,d)=\left\{
\begin{array}{ll}
\mathsf{accept} & V(T,m)=1,\\
\mathsf{revise} & V(T,m)=0,\ b>0,\\
\mathsf{leaf} & \begin{array}{l}b=0,\ d>0,\ \mathcal{F}_r(T)=\emptyset,\\
\mathcal{L}_{ns}(T)\neq\emptyset\end{array},\\
\mathsf{fail} & \mbox{otherwise.}
\end{array}\right.
\label{eq:repair-policy}
\end{equation}
Here $\mathsf{revise}$ and $\mathsf{leaf}$ invoke the two procedures below, and a reaction passing the validity check is grounded.
The leaf branch checks reaction grounding only; any coexisting structural error still fails final verification, so Equation~\ref{eq:repair-policy} enforces adding only below fixed leaves while leaving grounded reactions unchanged.

\subsection{Verifier-Guided Complete-Route Revision}
The first call generates a complete-route candidate directly from the RAG prompt without invoking a learned single-step model.
After rejection, later calls receive verifier diagnostics and may also receive USPTO lookup reactions, LocalRetro predictions \citep{localretro}, or routes retrieved for a failed intermediate; every output is reverified from scratch.
Complete-route regeneration can jointly revise reactions and intermediates, or decompose or bypass non-stock leaves upstream.
\method maintains the latest parseable route rather than a population or highest-progress candidate (local step counts do not ensure solvability; highest-progress retention gives 87.4\% vs. 88.4\% on Hard190, Appendix~C) and makes at most $B$ calls, resetting conversation history after $W$ stalled calls without replenishing $B$.

\subsection{Recursive Leaf Completion}
After $B$ revision calls, an attempt with no parseable route, no remaining recursion depth, or any reaction failure terminates; otherwise, each non-stock leaf becomes a residual subproblem.
For each leaf, \method first queries a zero-LLM-call USPTO reaction whose reactants are all in stock; if none exists, it recursively invokes the generator with subtree budget $B'$ and depth $d-1$.
It grafts a subroute only if the subroute is rooted at the leaf and passes $V$, then rechecks the complete route; this fixed boundary leaves grounded ancestor reactions unchanged while the full-route check catches global structural errors.

\begin{algorithm}[tb]
\caption{Verifier-gated multi-scale repair}
\label{alg:repair}
\begin{algorithmic}[1]
\REQUIRE target $m$, route budget $B$, subtree budget $B'$, depth $d$
\STATE $T\gets\textsc{ReviseRoute}(m,B)$
\STATE \textbf{if} $T\neq\emptyset$ and $V(T,m)$ accepts \textbf{then return} $T$
\STATE \textbf{if} $T=\emptyset$, $d=0$, or $V$ rejects a reaction \textbf{then return} failure
\FORALL{non-stock leaf $\ell$ of $T$}
  \STATE $Q\gets\textsc{CompleteLeaf}(\ell,B',d-1)$
  \STATE \textbf{if} $V(Q,\ell)$ accepts and $Q$ is rooted at $\ell$ \textbf{then} graft $Q$ into $T$ at $\ell$
\ENDFOR
\STATE \textbf{return} $T$ if $V(T,m)$ accepts; otherwise failure
\end{algorithmic}
\end{algorithm}

In Algorithm~\ref{alg:repair}, \textsc{ReviseRoute} returns the first accepted route or the latest parseable candidate at budget expiry, while \textsc{CompleteLeaf} uses the database fast path before depth-bounded generation.
Appendix~A (Algorithm~A.1) in the extended version gives parsing, history resets, the seen set, database completions, and graft validation.
\section{Experiments}

We organize the evaluation around four research questions (RQs).
\textbf{RQ1 (planning effectiveness):} does verifier-gated multi-scale repair improve success relative to one-shot RAG and search baselines?
\textbf{RQ2 (route quality):} what do complementary post-generation evaluations and route structure show about the accepted routes?
\textbf{RQ3 (planning behavior):} what do transition-model sensitivity and target overlap reveal about why route-level repair complements search?
\textbf{RQ4 (mechanism, scaling, and efficiency):} which repair stages drive the gains, how do restarts and generator choice affect success, and what inference cost is required?

\subsection{Setup}
\subsubsection{Benchmarks.} We adopt the four-benchmark suite of LLM-Syn-Planner \citep{llmsynplanner}: USPTO-derived Easy200 (200 easier targets) and Hard190 (190 hard targets), together with Pistachio-reach (150 targets) and Pistachio-hard (100 targets) derived from Pistachio \citep{pistachio}. All four benchmarks use the same eMolecules building-block catalog for purchasability.

\subsubsection{Success Rate (\sr).}
Following LLM-Syn-Planner \citep{llmsynplanner}, success requires a complete route whose reactions pass the template-based validity check and whose leaves occur in the building-block catalog.
Search planners satisfy the reaction constraint by construction, whereas LLM routes are checked after generation.
We use the same snapshots as LLM-Syn-Planner \citep{llmsynplanner}: about 270,000 USPTO-derived templates and 2.31 million eMolecules compounds \citep{emolecules}.
Across all accepted reactions in successful and failed Hard190 routes, 98.68\% pass exact template matching and only 1.32\% rely on the top-100 template-execution fallback (Appendix~A).

\subsubsection{Route Quality.}
We assess the quality of accepted routes with ChemCensor scores and a blinded LLM-judge comparison among \method, literature, and Retro* routes.
ChemCensor is a precedent-based checker that scores each reaction from 0 to 5 by matching its reaction center and non-reacting functional-group context against a USPTO-full library \citep{chemcensor}.
For the blinded comparison, an external LLM receives the three routes as randomly labeled A/B/C reaction-SMILES lists, flags major reaction incompatibilities and questionable terminal materials, and selects a preferred route without seeing the method identities.

\subsubsection{Generator and Budget.}
Our primary generator is DeepSeek-V4-flash; the generator-sensitivity analysis additionally evaluates OpenAI models.
Unless a named factor is varied, $W=3$, $d=2$, $B'=5$ per recursive subtarget, and five routes are retrieved; all recursive calls count toward usage.
Each condition uses a fixed per-attempt revision cap (Appendices~A--E in the extended version provide full algorithms, caps, leakage/ablation tables, blind evaluation, and route examples).
Bounded scaling allocates additional attempts only to targets unsolved by the base protocol; stalled history resets do not replenish budgets.

\subsubsection{Baselines.}
One-shot RAG is the first complete-route call without verifier feedback or subsequent calls.
We include reported LLM-Syn-Planner (LSP; $N=100$) \citep{llmsynplanner} and re-evaluate both LSP and AOT* \citep{aotstar} on Hard190 under the same DeepSeek-V4-flash generator, verifier, stock, and 2M-token cap (Table~\ref{tab:cost}).
Retro* and MCTS search baselines pair Syntheseus with template-MLP \citep{neuralsym}, LocalRetro \citep{localretro}, Graph2Edits \citep{graph2edits}, Chemformer \citep{chemformer}, MEGAN \citep{megan}, and RetroKNN \citep{retroknn} under the same target sets, stock, top-$k=50$, 100 calls/iterations, and 600\,s per-target limit.

\subsection{RQ1: Effectiveness against Baselines}

\begin{table*}[t]
\centering
\setlength{\tabcolsep}{3pt}
\begin{tabular}{lcccc}
\toprule
& \multicolumn{2}{c}{USPTO} & \multicolumn{2}{c}{Pistachio} \\
\cmidrule(lr){2-3}\cmidrule(lr){4-5}
Method & Easy200 & Hard190 & Reach & Hard \\
\midrule
\multicolumn{5}{l}{\textit{Retro* search}} \\
Retro* (template-MLP) & \textbf{100.0} & \textbf{92.1} & \textbf{100.0} & 76.0 \\
Retro* (LocalRetro) & 99.0 & 82.6 & \textbf{100.0} & 80.0 \\
Retro* (MEGAN) & \textbf{100.0} & 90.0 & 99.3 & \textbf{88.0} \\
Retro* (Graph2Edits) & 99.0 & 70.5 & 98.0 & 85.0 \\
Retro* (Chemformer) & 87.5 & 38.4 & 82.7 & 47.0 \\
Retro* (RetroKNN) & 99.0 & 82.1 & 99.3 & 83.0 \\
\midrule
\multicolumn{5}{l}{\textit{MCTS search}} \\
MCTS (template-MLP) & 96.0 & 49.5 & 90.0 & 52.0 \\
MCTS (LocalRetro) & 94.5 & 51.1 & 86.7 & 59.0 \\
MCTS (MEGAN) & 97.0 & 65.8 & 91.3 & 62.0 \\
MCTS (Graph2Edits) & 87.5 & 41.1 & 72.7 & 49.0 \\
MCTS (Chemformer) & 87.5 & 31.6 & 67.3 & 30.0 \\
MCTS (RetroKNN) & 94.5 & 53.7 & 84.0 & 62.0 \\
\midrule
\multicolumn{5}{l}{\textit{LLM planners}} \\
LLM-Syn-Planner (reported) & 93.0 & 62.1 & 96.7 & 74.0 \\
One-shot RAG & 66.5 & 23.7 & 37.3 & 21.0 \\
\method & \textbf{100.0}$\pm$0.0 & 88.4$\pm$0.5 & 99.8$\pm$0.4 & 97.0$\pm$1.0 \\
\method{} + scaling & \textbf{100.0} & \textbf{94.2} & \textbf{100.0} & \textbf{99.0} \\
\bottomrule
\end{tabular}
\caption{Cross-benchmark \sr (\%). \method reports three-run mean $\pm$ sample SD and \method+scaling reports separate bounded-scaling results. Baseline budgets and per-benchmark caps are given in the text and Appendix~A.}
\label{tab:cross}
\end{table*}

Table~\ref{tab:cross} summarizes cross-benchmark success: on Hard190, repair raises one-shot RAG from 23.7\% to $88.4\pm0.5\%$ (vs. 62.1\% for reported LSP, and 40.0\% for LSP or 58.4\% for AOT* under the matched 2M-token cap, Table~\ref{tab:cost}; one-shot Claude Opus 5 solves 51/190, 26.8\%).
Three-run averages reach 100.0\%, 99.8\%, and 97.0\% on Easy200, Pistachio-reach, and Pistachio-hard ($\leq 2$ points repeat variation), with first-attempt ($B=15$, no restart) Pistachio success already at 99.3\% and 87.0\% (vs. 37.3\% and 21.0\% for one-shot RAG).
Consistent with reference lengths (3.7, 5.5, 6.7, 7.5 steps across Easy200, Pistachio-reach, Hard190, Pistachio-hard), gains over reported LSP (+7.0, +3.1, +26.3, +23.0 points) peak on the deepest sets.
Bounded scaling reaches 94.2\% on Hard190 and 99.0\% on Pistachio-hard, the highest among evaluated methods.

Table~\ref{tab:retrieval-overlap} shows $<1.5\%$ of targets have a corpus neighbor at Morgan Tanimoto similarity $\geq 0.9$.
A four-level leakage audit (scaffold, reaction, intermediate, and single-route full coverage; Appendix~C) shows 37.4/20.7/36.6/0.3\% on Hard190 and 34.0/4.2/8.3/1.0\% on Pistachio-hard, confirming $\leq 1.0\%$ full-route copying.

\begin{table}[t]
\centering
\begin{tabular}{lcccc}
\toprule
Near-dup & \multicolumn{2}{c}{USPTO} & \multicolumn{2}{c}{Pistachio} \\
\cmidrule(lr){2-3}\cmidrule(lr){4-5}
Stats & Easy200 & Hard190 & Reach & Hard \\
\midrule
Prevalence & 1.0\% & 0.5\% & 1.3\% & 1.0\% \\
Solved/total & 2/2 & 1/1 & 2/2 & 1/1 \\
\bottomrule
\end{tabular}
\caption{RAG-corpus target overlap at similarity $\geq0.9$; counts are \method successes/near-duplicate targets.}
\label{tab:retrieval-overlap}
\end{table}

\subsection{RQ2: Route Quality under Complementary Evaluation}
We assess accepted routes through reaction-precedent support and blinded preference; these computational diagnostics complement verifier acceptance rather than testing laboratory operability.
Each comparison is target-matched; protocols and matched sets appear in Appendices~C and~D.

\subsubsection{Reaction Precedent.}
Table~\ref{tab:chemcensor} reports target-matched ChemCensor route means on Hard190.
Among LLM planners, \method outperforms both one-shot RAG (3.11 vs. 2.95) and the matched DeepSeek-V4-flash LSP baseline (2.39 vs. 0.82, ranking higher on 81.6\% of 38 shared targets).
On 125 targets shared with Retro* (template-MLP), Retro* scores higher (4.44 vs. 2.17), consistent with ChemCensor's USPTO precedent library favoring planners that directly execute USPTO templates.

\begin{table}[t]
\centering
\setlength{\tabcolsep}{1.5pt}
\begin{tabular}{lccc}
\toprule
Baseline & Shared & Baseline & \method \\
\midrule
Retro* search & 125 & \textbf{4.44} & 2.17 \\
One-shot RAG & 45 & 2.95 & \textbf{3.11} \\
LSP & 38 & 0.82 & \textbf{2.39} \\
\bottomrule
\end{tabular}
\caption{Hard190 ChemCensor route means (0--5) on shared targets.}
\label{tab:chemcensor}
\end{table}

\begin{table}[t]
\centering
\setlength{\tabcolsep}{1.5pt}
\begin{tabular}{lccc}
\toprule
Outcome & Count & All (\%) & Decisive (\%) \\
\midrule
\method preferred & 74 & 43.5 & \textbf{57.4} \\
Literature preferred & 32 & 18.8 & 24.8 \\
Retro* preferred & 23 & 13.5 & 17.8 \\
Tie & 36 & 21.2 & -- \\
Neither & 5 & 2.9 & -- \\
\bottomrule
\end{tabular}
\caption{Blinded three-way preferences on Hard190; decisive judgments exclude ties and neither.}
\label{tab:blind-main}
\end{table}

\subsubsection{Blinded Route Comparison.}
Table~\ref{tab:blind-main} shows three-way LLM-judge preferences: \method wins 74 cases vs. 32 (literature) and 23 (Retro*), yielding 43.5\% overall and 57.4\% decisive preference (95\% Wilson CI [48.7, 65.6]\%, above 33.3\% chance).
Two additional blinded judges likewise prefer \method over Retro* (51 vs. 27 with GPT-6-luna; 44 vs. 25 with DeepSeek-V4.1-flash; Appendix~D).
On held-out forward-model checks (Appendix~B), Hard190 all-step top-10 pass rates are 16.8\% for \method vs. 27.4\% for literature routes (67.4\% vs. 71.2\% step-level), indicating forward-model recall limits.
Appendix~D details the blind protocol and Appendix~E shows representative \method{} routes.

\subsubsection{Route Depth.}
Table~\ref{tab:route-length} reports mean reaction count over each planner's solved targets.
\method matches the depth of the two Retro* configurations on Hard190 and is only modestly longer elsewhere, indicating that higher completion does not require dramatically deeper plans despite having no shortest-path objective.

\subsection{RQ3: Why Route-Level Repair Complements Search}
Table~\ref{tab:cross} shows that stepwise search is highly transition-model dependent: on Hard190, changing only the single-step model moves Retro* from 38.4\% to 92.1\% and MCTS from 31.6\% to 65.8\%, consistent with RetrOrchestrator \citep{retrorchestrator}.
Search is limited to proposed disconnections, whereas complete-route revision can use downstream verifier feedback to redirect an upstream decision.

\begin{table}[t]
\centering
\setlength{\tabcolsep}{2.5pt}
\begin{tabular}{lcccc}
\toprule
& \multicolumn{2}{c}{USPTO} & \multicolumn{2}{c}{Pistachio} \\
\cmidrule(lr){2-3}\cmidrule(lr){4-5}
Planner & Easy200 & Hard190 & Reach & Hard \\
\midrule
\method & 3.0 & 5.6 & 4.0 & 5.4 \\
Retro* (MEGAN) & 2.4 & 5.5 & 3.4 & 4.7 \\
Retro* (template-MLP) & 2.4 & 6.5 & 3.7 & 5.0 \\
\bottomrule
\end{tabular}
\caption{Mean reaction steps over solved routes.}
\label{tab:route-length}
\end{table}

\begin{table}[t]
\centering
\setlength{\tabcolsep}{2.5pt}
\begin{tabular}{lrrr}
\toprule
Benchmark  & Both & \shortstack{\method\\only} & \shortstack{Search\\only} \\
\midrule
Hard190 (scaled diag.)  & 165 & 14 & 7 \\
Pistachio-reach (single att.) & 149 & 0 & 1 \\
Pistachio-hard (single att.) & 80 & 6 & 7 \\
\bottomrule
\end{tabular}
\caption{Matched-key overlap with strongest search baselines; neither-solved targets are omitted, and Easy200 keys could not be aligned. Rows reflect the diagnostic cohorts above (Appendix~C).}
\label{tab:target-overlap}
\end{table}

Table~\ref{tab:target-overlap} shows non-nested coverage: across the two hard sets, \method solves 20 targets missed by the strongest search baselines, while search solves 14 missed by \method.
A paired audit of the 14 Hard190 targets solved only by \method isolates the single-step candidate bottleneck.
Eleven initial complete-route proposals contained entirely template-grounded reactions and failed only at non-purchasable intermediates.
Their chemistry includes Lawesson-reagent thionation followed by lactam formation from an $\alpha$-bromoketone, convergent Suzuki coupling followed by sulfonylation and reductive amination, and late-stage benzyloxycarbonyl (Cbz) protection and $N$-alkylation of diazabicyclic scaffolds.
\method preserved these coherent route backbones while verifier-guided revision decomposed the residual intermediates into purchasable precursors.
By contrast, every corresponding Retro* search graph lacked at least one required disconnection among the template-MLP top-50 candidates.
Thus, holistic route proposals cross local candidate-coverage bottlenecks that prevent stepwise search from completing otherwise viable syntheses.
Appendix~C gives alignment details, confidence intervals, and the per-row run configurations for Table~\ref{tab:target-overlap} (Hard190 uses the 179-route bounded-scaling diagnostic cohort, while Pistachio-reach and Pistachio-hard use single-attempt $B=15$ runs solving 99.3\% and 87.0\%).

\subsection{RQ4: Mechanism, Scaling, and Inference Cost}

\begin{table}[t]
\centering
\setlength{\tabcolsep}{1.5pt}
\begin{tabular}{lcc}
\toprule
Configuration & \sr & $\Delta$ \\
\midrule
Full \method (single attempt) & \textbf{88.4} & $-$ \\
No repair (one-shot RAG) & 23.7 & $-64.7$ \\
Recursive leaf completion only ($B=1$) & 39.5 & $-48.9$ \\
Revision only ($d=0$) & 82.6 & $-5.8$ \\
No retrieval & 84.7 & $-3.7$ \\
\bottomrule
\end{tabular}
\caption{Ablation on Hard190. All rows use the same DeepSeek-V4-flash generator. $\Delta$ is relative to the full method averaged across three runs.}
\label{tab:abl}
\end{table}

\begin{table}[t]
\centering
\setlength{\tabcolsep}{2pt}
\begin{tabular}{@{}lrr@{}}
\toprule
Event & Target-runs & Rate (\%) \\
\midrule
Grounded, stock-incomplete state & 344/570 & 60.4 \\
\quad Resolved by route revision & 276/344 & 80.2 \\
\quad Not gate-eligible at budget end & 31/344 & 9.0 \\
\quad Persisted to leaf gate & 37/344 & 10.8 \\
\qquad Recovered by verified graft & 9/37 & 24.3 \\
\bottomrule
\end{tabular}
\caption{Verifier-state flow over three Hard190 runs ($B=40,d=2$).}
\label{tab:stage-outcomes}
\end{table}

\subsubsection{Component Ablation and Equal-Token Controls.}
Table~\ref{tab:abl} shows that one-shot RAG (23.7\%) and leaf completion alone ($B=1$, 39.5\%) fall far short of full \method (88.4\%), establishing complete-route revision as the primary gain source.
Revision only ($d=0$) reaches 82.6\%, a 5.8-point gap across independently sampled runs that mixes in revision variance, whereas Table~\ref{tab:stage-outcomes} isolates grafting on fixed upstream trajectories (+1.6 points).
Table~\ref{tab:equal-token} separates allocation from extra compute: under matched total token caps (50k/100k/250k) and matched extra budgets on unsolved grounded routes (+25k/50k/100k), \method outperforms both continued revision ($d=0$) and restarts.

\subsubsection{Repair-Scale Transitions.}
Table~\ref{tab:stage-outcomes} traces verifier-state flow across repair scales.
Continued revision resolves 276 of 344 grounded, stock-incomplete target-runs, so switching at the first non-stock leaf is premature.
Trace inspection shows 27 successful repairs that alter previously verified ancestor steps to bypass dead-end intermediates (while 73.62\% of revisions still preserve all verified reactions), confirming why global flexibility matters before freezing ancestors.
Of the 37 persistent states reaching the leaf gate, grafting recovers nine (raising fixed-upstream success from 495/570, 86.8\%, to 504/570, 88.4\%).
Retaining the highest-progress route instead of the latest parseable candidate lowers Hard190 success to 87.4\% (Appendix~C).

\begin{table}[t]
\centering
\setlength{\tabcolsep}{2pt}
\begin{tabular}{lccc}
\toprule
Policy & \multicolumn{3}{c}{Equal token budget} \\
\midrule
\textit{End-to-end total cap (\sr \%)} & 50k & 100k & 250k \\
\method & \textbf{54.7} & \textbf{65.8} & \textbf{76.8} \\
Revision only ($d=0$) & 51.6 & 64.7 & 74.2 \\
Restarts & 53.2 & 62.6 & 75.8 \\
\midrule
\textit{Post-revision rescue (\%)} & +25k & +50k & +100k \\
Leaf grafting (\method) & \textbf{13.8} & \textbf{17.2} & \textbf{20.7} \\
Continued revision & 3.8 & 7.7 & 7.7 \\
Restarts & 0.0 & 0.0 & 6.7 \\
\bottomrule
\end{tabular}
\caption{Hard190 equal-token allocation controls (DeepSeek-V4-flash). Top: full-pipeline \sr under fixed total token caps. Bottom: rescue rate on unsolved grounded routes given identical extra tokens.}
\label{tab:equal-token}
\end{table}

\subsubsection{Revision-Call and Retrieval Analysis.}
\begin{figure}[t]
\centering
\includegraphics[width=0.98\linewidth]{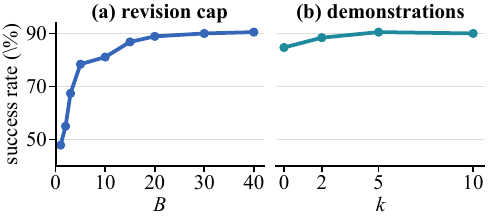}
\caption{Hard190 sensitivity to revision cap $B$ and retrieved demonstrations $k$.}
\label{fig:sens}
\end{figure}

Figure~\ref{fig:sens} shows revision success rising from 81.1\% ($B=10$) to 90.0\% ($B=30$) with only +0.5 points at $B=40$, while independent retrieval runs ($k=0,2,5,10$) reach 84.7\%, 88.4\%, 90.5\%, and 90.0\%, saturating near $k=5$.

\begin{table}[t]
\centering
\setlength{\tabcolsep}{5pt}
\begin{tabular}{lc}
\toprule
\method generator & \sr \\
\midrule
DeepSeek-V4-flash & $88.4\pm0.5$ \\
OpenAI GPT-5.4 & \textbf{96.8} \\
OpenAI GPT-5.4-mini & 93.7 \\
OpenAI GPT-5.5 & 91.6 \\
\bottomrule
\end{tabular}
\caption{Hard190 generator sensitivity. DeepSeek is a three-run mean; OpenAI rows are single runs.}
\label{tab:gen}
\end{table}

\subsubsection{Generator Sensitivity.}
Table~\ref{tab:gen} confirms generator dependence: GPT-5.4 reaches 96.8\% (184/190), GPT-5.4-mini 93.7\%, GPT-5.5 91.6\% (174/190), and DeepSeek-V4-flash 88.4\%.
Ten targets are solved by GPT-5.4 but not GPT-5.5, comprising one execution-error case and nine analyzable traces; across those nine traces, GPT-5.5 revisits the same non-stock leaf a median of 14 times, whereas GPT-5.4 decomposes it in six cases and avoids it upstream in three.
Thus, a newer generator does not necessarily improve closed-loop planning when it responds less effectively to repeated diagnostics.

\begin{table}[t]
\centering
\setlength{\tabcolsep}{2.5pt}
\begin{tabular}{lccc}
\toprule
Method & \sr (\%) & Tokens/tgt. & \$/tgt. \\
\midrule
\method (base) & \textbf{88.4} & \textbf{229k} & \textbf{\$0.0481} \\
AOT* & 58.4 & 388k & \$0.1001 \\
LLM-Syn-Planner & 40.0 & 838k & \$0.2156 \\
\bottomrule
\end{tabular}
\caption{Controlled Hard190 all-target usage (DeepSeek-V4-flash, same verifier/stock, 2M-token cap, including failures and recursion). Cost uses \$0.15/1M input and \$0.28/1M output tokens.}
\label{tab:cost}
\end{table}

\subsubsection{Cost and Runtime.}
Table~\ref{tab:cost} compares Hard190 performance across all 190 targets (including failures and recursion) under DeepSeek-V4-flash, the same verifier/stock, and a 2M-token cap: \method achieves 88.4\% \sr at 229k mean tokens (\$0.0481/target), beating AOT* (58.4\%, 388k, \$0.1001) and LLM-Syn-Planner (40.0\%, 838k, \$0.2156).
Even at 50k or 100k tokens (54.7\% or 65.8\% \sr, Table~\ref{tab:equal-token}), \method outperforms 2M-capped LLM-Syn-Planner and AOT* using roughly $17\times$ and $4\times$ fewer tokens; on solved targets alone, \method uses 4/15.4 median/mean calls (203k tokens, \$0.043).
Here 229k tokens and \$0.0481 apply to the unscaled base protocol (88.4\%), not the separate 94.2\% bounded-scaling run.
By contrast, local-GPU Retro* runs take 34.9--137.9\,s/target vs. 19.24\,min mean remote-API latency for \method, so efficiency claims apply only to LLM planners.
\section{Limitations}
Although the template-based reaction validity check, ChemCensor, and blinded LLM judges provide complementary evidence, our computational evaluation lacks wet-lab validation and does not assess conditions, yield, selectivity, purification, or route operability.
Algorithmically, \method operates at two repair granularities (complete-route revision and leaf grafting) without intermediate subtree repair, relies on the frozen template verifier and eMolecules catalog, and incurs higher per-target wall-clock latency via remote LLM calls than local-GPU tree search.
\section{Conclusion}
\method applies bounded complete-route revision before localizing generation to residual non-stock leaves.
Base three-run success averages $\geq 88.4\%$ across four benchmarks (\$0.0481 per Hard190 target including failures, beating matched LLM-Syn-Planner and AOT* runs), while separate bounded scaling reaches 94.2\% on Hard190 and 99.0\% on Pistachio-hard.
Trace and equal-token analyses show that route revision drives primary recovery (including changing verified ancestors) while leaf grafting recovers residual leaves.
ChemCensor favors \method over the evaluated LLM baselines (while template-executing Retro* scores higher on USPTO precedent), and blinded multi-judge comparisons prefer \method over Retro* and literature routes.

\FloatBarrier
\clearpage
\makeatletter
\let\label\rg@orig@label
\makeatother

\appendix
\setcounter{secnumdepth}{1}
\setcounter{section}{0}
\renewcommand{\thesection}{\Alph{section}}
\makeatletter
\@addtoreset{table}{section}\@addtoreset{figure}{section}\@addtoreset{algorithm}{section}
\makeatother
\renewcommand{\thetable}{\thesection.\arabic{table}}
\renewcommand{\thefigure}{\thesection.\arabic{figure}}
\renewcommand{\thealgorithm}{\thesection.\arabic{algorithm}}
\setcounter{figure}{0}\setcounter{table}{0}\setcounter{algorithm}{0}
{\setlength{\tabcolsep}{3pt}
\section{Implementation and Reproducibility Details}\label{app:repair}
This section specifies the benchmark resources, executable verifier, repair hints, inference settings, and exact control flow used in the experiments.
Main-paper Algorithm~\ref{main-alg:repair} summarizes the transition from complete-route revision to recursive leaf completion, while Algorithm~\ref{alg:repair-detailed} expands the history-reset rule, parse failures, cycle prevention, database fast path, and pointer-based grafting.
All large language model (LLM) calls generate complete routes or complete subroutes.

\subsection{Benchmarks and Data Sources}\label{app:data}
Following LLM-Syn-Planner \citep{llmsynplanner}, we use its publicly released benchmark snapshot containing the USPTO-derived Easy200 and Hard190 target sets and the Pistachio-reach and Pistachio-hard sets \citep{pistachio}.
The same snapshot supplies the frozen dictionary of about 270,000 USPTO-derived templates used by the reaction validity check, the fixed 2.31-million-compound eMolecules-derived building-block inventory \citep{emolecules}, and the route splits used to construct about 0.4 million target-deduplicated demonstrations.
Every planner comparison uses this common template dictionary and building-block snapshot.

\subsection{Verifier and Repair Protocol}\label{app:verifier_protocol}
The verifier follows the LLM-Syn-Planner-derived success criterion described in the main experimental setup: every reaction must pass the reaction validity check, and every terminal molecule must occur in the building-block catalog.
The same executable criterion supplies repair diagnostics and determines reported success.
Intermediate failures are returned as feedback, but evaluation records only whether the final complete route is accepted.
The verifier neither proposes reactions nor ranks or searches over routes.

\paragraph{Route Representation and Molecule Normalization.}
The verifier reads a route as a rooted JavaScript Object Notation (JSON) tree with a Simplified Molecular Input Line Entry System (SMILES) string at each node and precursor children under the key \texttt{children}. It traverses the tree top down and interprets each internal node as one retrosynthetic step, product $\leftarrow$ reactants. Every product, reactant, and leaf is parsed with RDKit; molecules that fail sanitization or canonicalization are rejected before template or stock lookup. Equality tests, duplicate checks, stock queries, and step identities use RDKit-canonical SMILES, so a parseable noncanonical emission is evaluated by its canonical molecule rather than its literal string.

\paragraph{Reaction Validity Check.}
The primary verifier freezes the LLM-Syn-Planner-derived reaction-validity procedure and its United States Patent and Trademark Office (USPTO)-derived template dictionary.
The checker first tests whether the canonicalized product and stated reactants jointly match a dictionary template with the same product and reactant cardinalities.
If this exact substructure test fails, it ranks the frozen template fingerprints by reaction-fingerprint similarity and accepts the step when one of the top 100 templates executes on the proposed product.
This second branch tests whether the proposed transformation is supported by an executable nearby template; it does not require that the executed template reproduce the stated reactants exactly.
Across all accepted reactions in successful and failed Hard190 routes, 98.68\% pass exact template matching directly and only 1.32\% rely on this top-100 template-execution fallback.
This step-level predicate is applied to every internal node independently of stock status; purchasability is checked separately at the leaves.

\paragraph{Purchasability and Rejection Rules.}
A terminal leaf is solved only when its canonical SMILES occurs in the eMolecules-derived building-block catalog; an exact-string fallback covers catalog entries already stored in canonical form.
A route is rejected if its canonicalized root differs from the target, it contains no reaction, or any product or reactant fails SMILES parsing.
Structural checks also reject products disconnected from previous disconnections, self-loops, duplicated canonical steps, invalid molecule-set updates, and disagreement between the serialized leaves and the induced terminal set.
Finally, every induced terminal molecule must be purchasable.

\paragraph{Diagnostics and Repair Hints.}
The diagnostic routine reports all current failures in tree order, including invalid SMILES, ungrounded reactions, disconnected products, self-loops, duplicated steps, inconsistent leaves, and non-stock leaves.
For an ungrounded reaction or non-stock leaf, the feedback builder first seeks a stock-complete USPTO lookup; otherwise, it retains up to five LocalRetro proposals that pass the reaction validity check, labels their reactants by purchasability, and retrieves up to two similar training routes for the affected molecule.
These candidates are advisory: the LLM may use one or propose another disconnection, and the verifier rechecks the returned complete route from scratch.

\paragraph{Stall Detection and History Reset.}
For each call, the implementation records $\mathrm{prog}=(v,-u)$, where $v$ counts steps passing all local verifier checks and $u$ counts non-stock leaves; an unparsable output receives the sentinel $(0,-99)$.
These tuples are compared lexicographically, first by $v$ and then by $-u$.
It compares consecutive outputs and retains the latest parseable candidate rather than selecting a highest-progress route, because local verified-step counts do not guarantee global route solvability (empirically, retaining the highest-$\mathrm{prog}$ route reaches 87.4\% vs. 88.4\% on Hard190; Appendix~\ref{app:analyses}).
After $W$ non-improving calls, the conversation returns to the initial prompt and retrieved demonstrations when at least two top-level calls remain.
The reset clears conversational history but does not replenish the attempt budget.

\paragraph{Budget Accounting.}
Each repair attempt has a fixed top-level call budget, and resetting stalled conversational history does not replenish it.
Every successful generator response, including recursive-subtarget calls, is included in the reported usage.
The base success rates in the main tables average three independent repetitions of the fixed configuration for each benchmark.

\paragraph{Reaction-Grounding Gate.}
Recursive leaf completion begins only after complete-route revision exhausts its budget.
It is skipped if the last parseable route contains an ungrounded step; otherwise, each non-stock leaf becomes a subtarget in tree order.
The gate tests reaction grounding only; any remaining structural failure persists to the final complete-route check and causes rejection.
Thus, the stock-only state in Figure~\ref{main-fig:method} denotes the acceptance-eligible subset of this gate rather than a separate implementation check.

The implementation first checks a USPTO reaction lookup for a single-step decomposition whose reactants are all in stock.
If found, it grafts this zero-LLM-call completion directly.
Otherwise, it recursively calls Algorithm~\ref{alg:repair-detailed} on the leaf with budget $B'$, depth $d-1$, and the ancestor seen set.

The leaf is addressed by pointer, so an equal molecule elsewhere is unchanged.
An LLM subroute is grafted only when its root matches the leaf and the subroute passes $V$; the database fast path is grafted by construction without this intermediate call.
After all candidate grafts, the caller rechecks the complete route; only a fully valid result counts as solved.

\paragraph{Hints and Retrieval.}
The initial prompt contains the target and up to five complete routes retrieved from a target-deduplicated corpus of about 0.4 million literature routes.
Retrieval ranks routes by Tanimoto similarity between radius-2 Morgan fingerprints.
No LocalRetro prediction or database disconnection is supplied before the first call.

After an audit, failed reactions and non-stock leaves may receive a stock-complete USPTO lookup, a LocalRetro prediction filtered by the reaction validity check, and up to two additional routes retrieved for that intermediate.
Candidate reactions include exact reactant SMILES, but remain advisory until the returned complete route passes the verifier.
The initial and feedback prompts ask the model to reproduce candidate reactants exactly.

\subsection{Detailed Repair Algorithm}
The top-level invocation initializes the seen set $S$ to empty.
The routine retains its latest parseable candidate for diagnostics, but the caller records success only when the final complete-route verifier accepts it.
\begin{algorithm}[H]
\caption{Detailed \method repair loop}
\label{alg:repair-detailed}
\begin{algorithmic}[1]
\REQUIRE target $m$, budgets $B,B'$, stall window $W$, depth $d$, seen set $S$
\STATE initialize history $H$; $last\gets\emptyset$; $q\gets(-\infty,-\infty)$; $stall\gets0$
\FOR{$i = 1$ to $B$}
  \STATE $C \gets$ LLM route from history $H$
  \STATE \textbf{if} $C$ parses \textbf{then} $last\gets C$
  \STATE $(valid,failures,\cdot) \gets V(C,m)$
  \IF{$valid$} \RETURN $C$ \ENDIF
  \IF{$\mathrm{prog}(C)>q$}
    \STATE $stall\gets0$
  \ELSE
    \STATE $stall\gets stall+1$
  \ENDIF
  \STATE $q\gets\mathrm{prog}(C)$
  \IF{$stall\geq W$ and $i<B-1$}
    \STATE reset $H$; $q\gets(-\infty,-\infty)$; $stall\gets0$
  \ELSE
    \STATE append $C$ and diagnostics$(failures)$ to $H$
  \ENDIF
\ENDFOR
\IF{$d=0$ or $last=\emptyset$ or $last$ has an ungrounded step} \RETURN $last$ \COMMENT{unsolved diagnostic output} \ENDIF
\FORALL{non-stock leaf $\ell$ of $last$ with $\ell\notin S$}
  \STATE $Q\gets$ stock-complete database step for $\ell$, if available
  \IF{$Q\neq\emptyset$}
    \STATE graft $Q$ into $last$ at $\ell$
  \ELSE
    \STATE $Q\gets\textsc{Repair}(\ell,B',B',W,d-1,S\cup\{\ell\})$
    \STATE \textbf{if} $V(Q,\ell)$ accepts and $Q$ is rooted at $\ell$ \textbf{then} graft $Q$ into $last$ at $\ell$
  \ENDIF
\ENDFOR
\RETURN $last$ \COMMENT{caller records success only if the full check accepts}
\end{algorithmic}
\end{algorithm}
\FloatBarrier

\subsection{Hyperparameters and Inference Protocol}\label{app:hyperparameters}
Unless a named factor is varied, the stall window is $W=3$, the recursion depth is $d=2$, the recursive-subtarget budget is $B'=5$, and the initial prompt retrieves five routes.
The top-level cap $B$ bounds complete-route revision, and the sensitivity analysis varies it explicitly.
Every recursive subtarget receives at most five calls.
Each reported three-run mean reuses one fixed inference configuration across all repetitions.
Bounded-scaling results are reported separately and are not averaged into the three-run estimate.

For the reported base runs, Hard190 uses $B=40$ and one attempt per target, Easy200 uses $B=40$ and at most two fresh attempts per target, and Pistachio-reach and Pistachio-hard use $B=15$ per attempt and at most five fresh attempts per target (first-attempt single-run success without restarts is 99.3\% on Pistachio-reach and 87.0\% on Pistachio-hard, vs. 37.3\% and 21.0\% for one-shot RAG).
A fresh attempt restarts from the initial prompt with a new model context; it is distinct from the within-attempt history-reset branch of Algorithm~\ref{alg:repair-detailed}.
Bounded scaling is applied only to targets unsolved by the corresponding base run and uses $B=40$ with at most five fresh attempts.

\paragraph{Computing Environment.}
Experiments ran on Ubuntu 22.04 with two Intel Xeon Platinum 8368 processors, 503 GiB of system memory, and eight NVIDIA A800-SXM4 GPUs with 40 GiB each.
Route generation used remote chat-completions APIs and did not require a local GPU; local GPUs served the single-step models and search baselines.
The reference environment used Python 3.10, RDKit 2023.9.6, RDChiral 1.1.0, NumPy 1.26.4, SciPy 1.13.1, Syntheseus 0.7.2, Requests 2.33.1, \texttt{langchain-community} 0.4.1, \texttt{langchain-core} 1.3.3, and FAISS-CPU 1.13.2.

\paragraph{Generator Interface and Decoding.}
The primary model is DeepSeek-V4-flash.
We access it through a chat application programming interface (API) compatible with OpenAI and allow up to 32,000 output tokens.
Temperature, top-$p$, and seed are left unspecified.
Transport failures or empty responses are retried up to eight times without consuming a planning iteration.
For generator sensitivity, the same history is sent to the listed OpenAI model through Codex in a read-only sandbox.
Neither interface exposes a decoding seed.

\subsection{Broader Impact}
\method focuses LLM calls on verifier-defined route completion and can accelerate computational triage.
Like other systems for multistep retrosynthesis planning, it may also be applied to hazardous targets; deployments should therefore screen targets and building blocks and enforce appropriate access controls.
\section{Held-Out Forward-Model Diagnostics}\label{app:tables}
We use three forward models that are absent from both generation and verification: ReactionT5 (RT5) \citep{reactiont5}, the Molecular Transformer (MT) \citep{moltransformer}, and LocalTransform (LT) \citep{localtransform}.
For compactness, Table~\ref{tab:rt} abbreviates \method as RG and literature ground truth as GT.

\begin{table}[!h]
\centering
\setlength{\tabcolsep}{1pt}
\begin{tabular}{llccccc}
\toprule
& & \multicolumn{4}{c}{Step top-10 (\%)} & \shortstack{All-step\\OR} \\
\cmidrule(lr){3-6}
Benchmark & Set & RT5 & MT & LT & OR & (\%) \\
\midrule
Hard190 & RG & 35.3 & 18.1 & 55.8 & 67.4 & 16.8 \\
        & GT & 35.6 & 19.6 & 55.6 & 71.2 & 27.4 \\
\midrule
Easy200 & RG & 39.8 & 24.6 & 73.7 & 81.5 & 59.8 \\
        & GT & 44.3 & 27.2 & 72.6 & 85.2 & 62.8 \\
\midrule
Pistachio-hard & RG & 33.1 & 14.8 & 65.5 & 69.4 & 17.7 \\
Pistachio-reach & RG & 40.1 & 23.1 & 77.8 & 81.0 & 48.7 \\
\bottomrule
\end{tabular}
\caption{Held-out forward-model diagnostics. Step OR counts a reaction when at least one model recovers its recorded product among the top-10 predictions; all-step OR requires this condition for every reaction in a route.}
\label{tab:rt}
\end{table}
\FloatBarrier

Reference routes are available for the USPTO-derived Hard190 and Easy200 benchmarks.
LT is less independent than RT5 and MT because it shares a local-reactivity modeling lineage with the LocalRetro source of repair hints.

At the step level, the OR ensemble corroborates 67.4\% of \method reactions and 71.2\% of ground-truth reactions on Hard190, compared with 81.5\% and 85.2\% on Easy200.
The corresponding gaps are 3.8 and 3.7 percentage points.
For each individual forward model on Hard190, the displayed \method--ground-truth gap is at most 1.5 percentage points.

The stricter all-step criterion gives 16.8\% versus 27.4\% on Hard190 and 59.8\% versus 62.8\% on Easy200.
Because the ensemble also misses many recorded literature reactions, these values measure agreement with held-out predictors rather than experimental feasibility.
\section{Additional Experimental Analyses}\label{app:analyses}
The following analyses reuse the reported routes and target outcomes.
They examine uncertainty, retrieval overlap, search-candidate coverage, component ablations, inference scaling, generator sensitivity, and ChemCensor scores.
We abbreviate success rate as SR, confidence interval as CI, standard deviation as SD, retrieval-augmented generation as RAG, the template-scoring multilayer perceptron as template-MLP, and Molecule Edit Graph Attention Network as MEGAN.

\paragraph{Retrieval Overlap and Four-Level Leakage Audit.}
Fewer than 1.5\% of targets on any benchmark have a retrieval-corpus neighbor whose target product reaches Morgan Tanimoto similarity 0.9.
The near-duplicate strata contain 2/200 Easy200, 1/190 Hard190, 2/150 Pistachio-reach, and 1/100 Pistachio-hard targets; all six are solved.
Main Table~\ref{main-tab:retrieval-overlap} reports all four strata, showing that near-duplicate retrieval cannot account for the broad performance gain.
Table~\ref{tab:leakage-4level} extends this audit beyond target similarity to Bemis--Murcko scaffold match, mean within-route reaction overlap, intermediate overlap, and full-route coverage by any single corpus route: at most 1.0\% of solved routes are fully covered by a single retrieval-corpus route.

\begin{table}[!h]
\centering
\setlength{\tabcolsep}{3pt}
\begin{tabular}{lcccc}
\toprule
Benchmark & Scaffold & Rxn overlap & Interm. & Full-route \\
\midrule
Hard190 & 37.4\% & 20.7\% & 36.6\% & 0.3\% \\
Pistachio-hard & 34.0\% & 4.2\% & 8.3\% & 1.0\% \\
\bottomrule
\end{tabular}
\caption{Four-level retrieval leakage audit against the demonstration corpus (scaffold match, mean within-route reaction overlap, intermediate overlap, and full coverage by one corpus route).}
\label{tab:leakage-4level}
\end{table}

\paragraph{Multiseed Uncertainty and Paired Target Overlap.}
Table~\ref{tab:stat-ci} summarizes variation across the three independent \method repetitions reported in the main paper.
Table~\ref{tab:stat-overlap} complements aggregate success with paired target overlap against search.

\begin{table}[!h]
\centering
\setlength{\tabcolsep}{3pt}
\begin{tabular}{lcc}
\toprule
Benchmark & \sr mean $\pm$ SD & 95\% CI \\
\midrule
Easy200 & $100.0\pm0.0$ & [100.0, 100.0] \\
Hard190 & $88.4\pm0.5$ & [87.2, 89.6] \\
Pistachio-reach & $99.8\pm0.4$ & [98.8, 100.0] \\
Pistachio-hard & $97.0\pm1.0$ & [94.5, 99.5] \\
\bottomrule
\end{tabular}
\caption{Three-run \method stability. Confidence intervals are two-sided $t$ intervals over run-level success rates, clipped to the valid percentage range.}
\label{tab:stat-ci}
\end{table}

\begin{table}[!h]
\centering
\setlength{\tabcolsep}{1pt}
\begin{tabular}{lccccc}
\toprule
Set & $N$ & Both & \shortstack{RG\\only} & \shortstack{Search\\only} & Neither \\
\midrule
Hard190 (scaled) & 187 & 165 & 14 & 7 & 1 \\
Pist.-reach (1 att.) & 150 & 149 & 0 & 1 & 0 \\
Pist.-hard (1 att.) & 99 & 80 & 6 & 7 & 6 \\
\bottomrule
\end{tabular}
\caption{Per-target overlap with the strongest search row in Main Table~\ref{main-tab:cross}. $N$ is the number of matched targets; RG denotes \method. Hard190 uses the 179-route bounded-scaling diagnostic cohort (94.2\%), while Pistachio-reach and Pistachio-hard use single-attempt ($B=15$, no restart) runs (99.3\% and 87.0\%). The comparator is template-MLP for Hard190 and Pistachio-reach, and MEGAN for Pistachio-hard.}
\label{tab:stat-overlap}
\end{table}

\paragraph{Search-Candidate Bottleneck Audit.}
Table~\ref{tab:stat-overlap} identifies 14 Hard190 targets solved only by \method.
We inspect each against the corresponding Retro*+template-MLP search graph.
Products and reactants are RDKit-canonicalized, reactant order is ignored, and a disconnection is counted as covered only when the search trace records the same product and canonical reactant set among the top-50 proposals for that expansion.
For 11 targets, the initial complete-route proposal already passes the reaction validity check at every step and fails only because at least one terminal intermediate is not purchasable.
For all 14 targets, the corresponding Retro* graph lacks at least one disconnection used by the accepted \method route among the template-MLP top-50 candidates.
Table~\ref{tab:bottleneck-audit} separates these two observations: the first identifies reusable route context, while the second identifies a candidate-coverage limit for stepwise search.

\begin{table}[!h]
\centering
\setlength{\tabcolsep}{2pt}
\begin{tabular}{@{}lr@{}}
\toprule
Audited property & Targets \\
\midrule
\method-only Hard190 targets & 14 \\
Initial route grounded; stock incomplete & 11 \\
Required step absent from Retro* top-50 & 14 \\
\bottomrule
\end{tabular}
\caption{Paired audit of Hard190 targets solved only by \method.}
\label{tab:bottleneck-audit}
\end{table}

The accepted routes include Lawesson-reagent thionation followed by lactam formation from an $\alpha$-bromoketone, convergent Suzuki coupling followed by sulfonylation and reductive amination, and late-stage benzyloxycarbonyl protection and $N$-alkylation of diazabicyclic scaffolds.
In these cases, verifier-guided revision retains the coherent route backbone while replacing or decomposing the residual non-stock intermediate.

\paragraph{Component Ablation and Fixed-Trajectory Accounting.}
All component controls use the same Hard190 targets, generator, verifier, and default hyperparameters except for the component disabled in Main Table~\ref{main-tab:abl}.
The $B=1$ leaf-completion-only control reaches 39.5\%, showing that local completion cannot replace repeated complete-route revision.
Because this control deliberately restricts route-level revision to the first call, it isolates the leaf mechanism rather than matching the full method's maximum call allowance.
The revision-only control retains the full top-level cap but sets $d=0$; it reaches 82.6\%, compared with the 88.4\% three-run mean of the full method.
Across those three full repetitions, 495/570 target-runs succeed before the leaf stage, and verified grafts recover nine additional cases, raising success from 86.8\% to 88.4\% with upstream generations held fixed.
The verifier-state log contains 344 grounded, stock-incomplete states: continued revision resolves 276, 31 do not satisfy the terminal gate at budget end, and 37 enter leaf completion.
Nine of those 37 residual cases are accepted after grafting.
The within-run transition count is the direct isolation of grafting's incremental contribution because it compares each trajectory before and after leaf completion without changing its upstream generations.
Trace inspection also shows 27 successful Hard190 repairs that alter previously verified ancestor steps to bypass dead-end intermediates (while 73.62\% of revisions still preserve all verified reactions), explaining why complete-route revision precedes local grafting.
Retaining the highest-$\mathrm{prog}$ route instead of the latest parseable candidate lowers Hard190 success to 87.4\% (vs. 88.4\%).
Main Table~\ref{main-tab:equal-token} further confirms that under matched end-to-end token caps (50k/100k/250k) and matched extra post-revision tokens (25k/50k/100k), \method's multi-scale policy outperforms both continued revision and restarts.
Together, the controls and fixed-trajectory accounting support the asymmetric mechanism in the main paper: route revision supplies most recovery, while leaf completion adds a distinct residual set of successes after revision is exhausted.

\paragraph{Multiseed Stability and Test-Time Scaling.}
We evaluate the DeepSeek-V4-flash setting with three independent repetitions on all four benchmarks.
Main Table~\ref{main-tab:cross} reports the three-run mean and sample standard deviation alongside the bounded-scaling result.
The small standard deviations establish stability across repetitions, while bounded scaling measures additional recovery under a larger inference allocation.

\paragraph{Revision-Call and Retrieval Analysis.}
Main Figure~\ref{main-fig:sens} reports complete-route success at successive call caps $B$ and over retrieved route demonstrations $k$ on Hard190.
Success rises from 81.1\% at $B=10$ to 88.9\% at $B=20$ and 90.0\% at $B=30$, then changes by only 0.5 points at $B=40$.
Removing retrieved demonstrations gives 84.7\% at $k=0$; $k=2,5,10$ yield 88.4\%, 90.5\%, and 90.0\%, respectively, so increasing $k$ from the default 5 to 10 provides no gain.
These analyses show diminishing cumulative revision gains near $B=40$ and stable retrieval performance near $k=5$.

\paragraph{Generator Sensitivity.}
Main Table~\ref{main-tab:gen} changes only the LLM generator while retaining the same \method repair procedure, Hard190 targets, verifier, and inference allocation.
By contrast, direct one-shot prompting of a stronger frontier model (Claude Opus 5) without the repair workflow solves only 51/190 (26.8\%) on Hard190.
Ten Hard190 targets are solved by GPT-5.4 (184/190, 96.8\%) but not GPT-5.5 (174/190, 91.6\%), comprising one execution-error case and nine analyzable traces.
For those nine traces, we canonicalize the non-stock leaves reported after every verifier call and count repeated appearances of the same unresolved molecule.
GPT-5.5 returns to the same leaf a median of 14 times.
Comparing the accepted GPT-5.4 routes with these traces shows that GPT-5.4 decomposes the recurring intermediate in six cases and changes an upstream disconnection to avoid it in three.
This controlled sweep shows that end-to-end performance depends on how the generator responds to repeated verifier feedback, not simply on model recency.
\FloatBarrier

\subsection{Inference Usage, Cost, and Runtime}\label{app:cost}
Main Table~\ref{main-tab:cost} reports the controlled Hard190 comparison across all 190 targets (including failures and recursive calls) under the same DeepSeek-V4-flash generator, frozen verifier, eMolecules stock, and a 2M-token per-target cap: \method reaches 88.4\% \sr at 229k mean tokens and \$0.0481 per target, outperforming AOT* (58.4\%, 388k, \$0.1001) and LLM-Syn-Planner (LSP; 40.0\%, 838k, \$0.2156).
Note that 229k tokens and \$0.0481 measure the unscaled single-attempt base protocol (88.4\% \sr), distinct from the separate bounded-scaling run (94.2\% \sr).
Table~\ref{tab:cost-full} additionally preserves the historical solved-target vs. logged-start audit: for \method, solved target-runs average 4/15.4 median/mean calls and 203,464 tokens (\$0.043), whereas the historical LSP log contains 3,592 responses from 57 starts (53 terminal, four interrupted) normalized per start.
Tokens combine prompt and completion tokens, and cost uses \$0.15/1M input and \$0.28/1M output tokens.
For wall-clock runtime, local-GPU Retro* baselines take 34.9--137.9\,s per target across single-step models compared with 19.24\,min mean remote-API latency for \method, so efficiency claims apply only to LLM-based planners.

\begin{table}[!h]
\centering
{\small
\setlength{\tabcolsep}{2.2pt}
\begin{tabular}{lcccc}
\toprule
Method & Cohort & Calls & Tokens & \$/tgt. \\
\midrule
\method (base) & All 190 & -- & 229k & \$0.0481 \\
AOT* (2M cap) & All 190 & -- & 388k & \$0.1001 \\
LSP (2M cap) & All 190 & -- & 838k & \$0.2156 \\
\midrule
\method & Solved & 4 / 15.4 & 203,464 & \$0.043 \\
LSP (hist.) & Started & 60 / 63.0 & 1,002,089 & \$0.257 \\
\bottomrule
\end{tabular}
}
\caption{Hard190 LLM usage under DeepSeek-V4-flash (median/mean calls, tokens/target, and cost/target): controlled all-target comparison (top, 2M-token cap including failures) and historical solved/started logs (bottom).}
\label{tab:cost-full}
\end{table}

The median of four calls supports early verifier acceptance avoiding full-budget expenditure on targets solved quickly.

\subsection{Held-Out Precedent Checker (ChemCensor)}\label{app:chemcensor}
We score accepted Hard190 routes with the held-out ChemCensor reaction-precedent checker \citep{chemcensor}.
For LLM-Syn-Planner (LSP), we follow the released population-selection logic, initialization and modification prompts, population size 10, and offspring size 5, using DeepSeek-V4-flash, the same Hard190 targets, and the same eMolecules inventory.
Table~\ref{tab:chemcensor-full} summarizes the matched-target comparisons in main-paper Table~\ref{main-tab:chemcensor} under the same mean-per-route metric.

The ChemCensor precedent library is built from USPTO reactions, so the literature set is in-distribution: among the 1,230 ground-truth reaction steps successfully scored, 91.1\% receive the exact-precedent score 5. We therefore treat ground truth only as an upper reference and compare generated routes across methods on matched targets.

On shared targets, \method scores 3.11 versus 2.95 for one-shot RAG and 2.39 versus 0.82 for LSP.
It ranks above the latter on 31 of 38 matched targets, giving the 81.6\% rate reported in the main paper.
Retro* scores higher, 4.44 versus 2.17, as expected from a planner whose reactions execute USPTO-derived templates.
Table~\ref{tab:stat-overlap} supplies a complementary coverage view: \method solves 14 Hard190 targets missed by Retro*+template-MLP, whereas search solves seven missed by \method.
Matched-target route means separate reaction-precedent support from target coverage, which is analyzed independently in Table~\ref{tab:stat-overlap}.

\begin{table}[H]
\centering
\setlength{\tabcolsep}{1pt}
\begin{tabular}{lccc}
\toprule
Baseline & Shared & Baseline & \method \\
\midrule
Retro* search & 125 & \textbf{4.44} & 2.17 \\
One-shot RAG & 45 & 2.95 & \textbf{3.11} \\
LSP & 38 & 0.82 & \textbf{2.39} \\
\bottomrule
\end{tabular}
\caption{Hard190 ChemCensor means on a scale from 0 to 5 for targets shared by each baseline and \method. Scores are averaged within each route before averaging across targets.}
\label{tab:chemcensor-full}
\end{table}
\FloatBarrier
\section{Blinded LLM-Judge Route Comparison}
\label{app:blind-eval}

This evaluation compares route-level plausibility without exposing method identities to the evaluator.
For each target, an external LLM inspects retrosynthetic reaction SMILES, flags major incompatibilities, and selects one preferred route or returns a tie or neither judgment.

\paragraph{Comparison Set.}
The three-way comparison contains 170 Hard190 targets for which \method, the literature set, and Retro*+template-MLP all provide routes.
Each target contributes exactly one route from each source.

\paragraph{Blinding and Rubric.}
For each shared target, the prompt-packet generator converts the three routes to retrosynthetic reaction-SMILES lists, randomly assigns blinded labels A/B/C with a fixed seed, writes an evaluator prompt, and keeps the method identities only in a separate answer key.
The rubric asks the evaluator to flag major reaction incompatibilities, judge terminal purchasability plausibility without claiming supplier lookup, and state an overall preference.
It prohibits numeric route scores; the aggregate analysis uses only categorical preferences.

\paragraph{Assignment and Aggregation.}
Five independent Codex evaluator instances receive 34 disjoint items each, so every target receives one judgment.
The evaluators see only the blinded prompts and rubric; method labels are restored after all preferences are collected.
The A/B/C assignment uses random seed 20260630.
Main-paper Table~\ref{main-tab:blind-main} summarizes the unblinded preference aggregates.
Judges also flagged route-level issues, including truncated leaves, atom-loss steps, missing activation logic, specialized terminal intermediates, and stereochemical or protecting-group ambiguity in both \method and comparator routes.

\paragraph{Outcome Uncertainty.}
The 170 judgments contain 129 decisive preferences, of which 74 select \method.
The resulting 57.4\% decisive preference rate has a 95\% Wilson interval of [48.7, 65.6]\%.
Against an equal three-way preference probability of one third, a one-sided exact binomial test gives $p=1.9\times10^{-8}$.
This test quantifies the preference result under the stated evaluator protocol; it does not convert the judgment into an experimental chemistry measurement.

\paragraph{Paired Route Diagnostics.}
The blinded packets and structured evaluator outputs also support the paired diagnostics in Table~\ref{tab:blind-diagnostics}.
Reaction steps are counted directly from each route packet.
A major flag is one entry returned under \texttt{major\_incompatibilities}; the evaluator produces these flags before method identities are restored.

\begin{table}[H]
\centering
\setlength{\tabcolsep}{2pt}
\begin{tabular}{lccc}
\toprule
Source & Steps mean/med. & Flags mean & No flag (\%) \\
\midrule
\method & 5.62 / 5 & 1.52 & 7.6 \\
Literature & 6.60 / 6 & 1.54 & 4.7 \\
Retro* & 6.45 / 5.5 & 1.68 & 4.7 \\
\bottomrule
\end{tabular}
\caption{Route structure and evaluator flags on the same 170 blinded targets.}
\label{tab:blind-diagnostics}
\end{table}

\method routes are shorter on average than both alternatives in this shared-target set, while receiving a comparable or lower number of major flags.
Thus, the preference advantage is not explained by producing longer, more elaborated routes.

\paragraph{Multi-Judge Robustness.}
To verify that the preference result is not an artifact of a single evaluator model, we repeat the identical blinded three-way evaluation across all 170 packets using two additional independent LLM judges: GPT-6-luna and DeepSeek-V4.1-flash.
Consistent with the primary Codex judge (74 \method vs. 23 Retro*), both additional judges favor \method over Retro* by clear margins: 51 vs. 27 with GPT-6-luna and 44 vs. 25 with DeepSeek-V4.1-flash.

This protocol measures relative route-level preference under the stated rubric; it is neither a numeric chemical score nor experimental validation.
\section{Example Routes}\label{app:examples}
Figures~\ref{fig:demo1}, \ref{fig:demo2}, and~\ref{fig:demo3} show representative Hard190 routes produced by \method.
Each literal route tree places the target at the root in blue, intermediates in gray, and purchasable leaves in green.
These structural roles are distinct from the status colors used in the schematic main-paper Figures~\ref{main-fig:paradigms} and~\ref{main-fig:method}.
Each route satisfies the verifier-defined reaction-validity and stock-completion criteria.
They illustrate the accepted route structures, while main-paper Table~\ref{main-tab:stage-outcomes} quantifies outcomes across the two repair scales.

\begin{figure}[H]
\centering
\includegraphics[width=0.84\columnwidth]{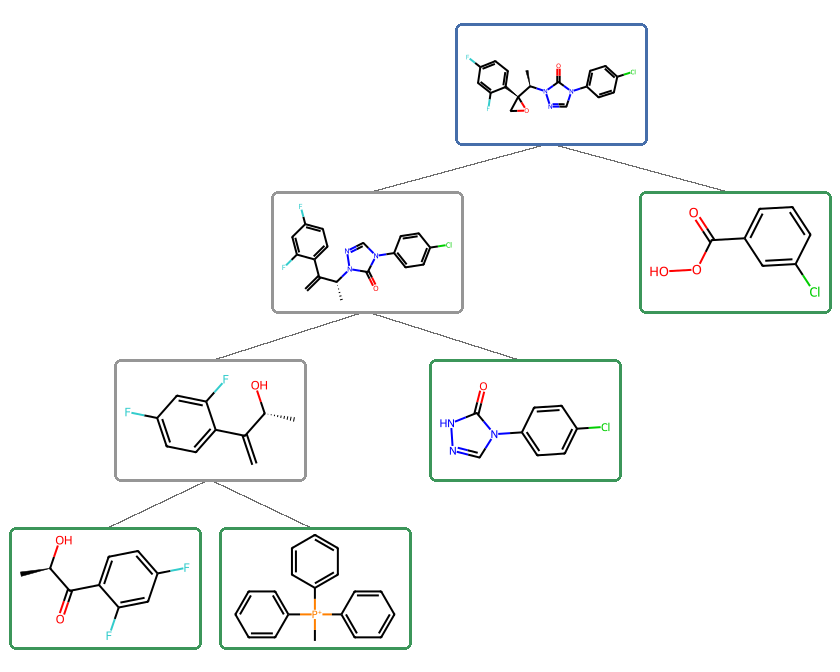}
\caption{Three-step route to a chlorophenyl-triazolone bearing a difluorophenyl epoxide.}
\label{fig:demo1}
\end{figure}

\begin{figure}[H]
\centering
\includegraphics[width=0.63\columnwidth]{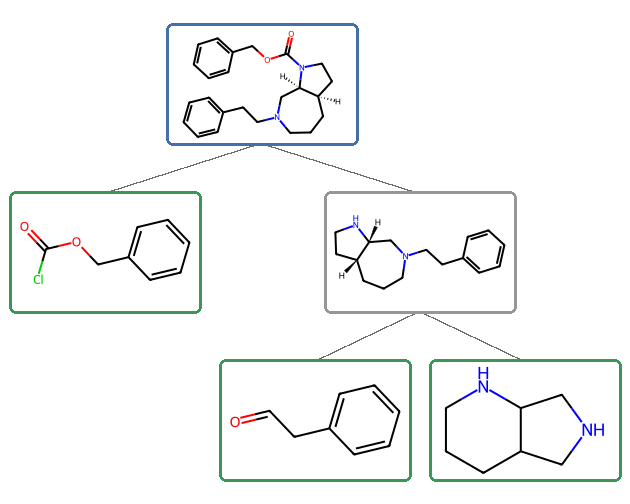}
\caption{Two-step route to a benzyloxycarbonyl-protected diazabicyclic amine.}
\label{fig:demo2}
\end{figure}

\begin{figure}[H]
\centering
\includegraphics[width=0.84\columnwidth]{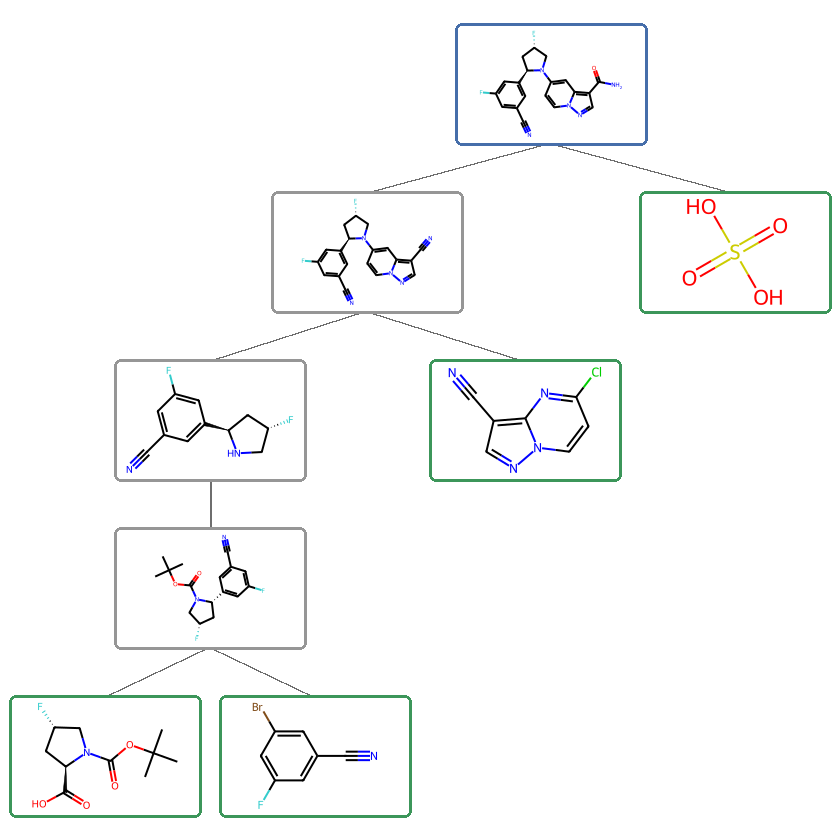}
\caption{Four-step verifier-accepted route with one convergent intermediate and purchasable terminal building blocks.}
\label{fig:demo3}
\end{figure}
}

\setcounter{secnumdepth}{0}
\FloatBarrier
\section*{Acknowledgments}
This work was supported by the New Generation Artificial Intelligence-National Science and Technology Major Project (Grant No. 2026ZD0124701).

\bibliography{refs}

@inproceedings{retrostar,
  title     = {Retro*: Learning Retrosynthetic Planning with Neural Guided {A*} Search},
  author    = {Chen, Binghong and Li, Chengtao and Dai, Hanjun and Song, Le},
  booktitle = {Proceedings of the 37th International Conference on Machine Learning},
  series    = {Proceedings of Machine Learning Research},
  volume    = {119},
  pages     = {1608--1616},
  publisher = {PMLR},
  year      = {2020},
  url       = {https://proceedings.mlr.press/v119/chen20k.html}
}

@article{mcts_retro,
  title   = {Planning Chemical Syntheses with Deep Neural Networks and Symbolic AI},
  author  = {Segler, Marwin H. S. and Preuss, Mike and Waller, Mark P.},
  journal = {Nature},
  volume  = {555},
  number  = {7698},
  pages   = {604--610},
  year    = {2018},
  doi     = {10.1038/nature25978}
}

@article{coreywipke1969,
  title   = {Computer-Assisted Design of Complex Organic Syntheses},
  author  = {Corey, E. J. and Wipke, W. Todd},
  journal = {Science},
  volume  = {166},
  number  = {3902},
  pages   = {178--192},
  year    = {1969},
  doi     = {10.1126/science.166.3902.178}
}

@article{neuralsym,
  title   = {Neural-Symbolic Machine Learning for Retrosynthesis and Reaction Prediction},
  author  = {Segler, Marwin H. S. and Waller, Mark P.},
  journal = {Chemistry - A European Journal},
  volume  = {23},
  number  = {25},
  pages   = {5966--5971},
  year    = {2017},
  doi     = {10.1002/chem.201605499}
}

@article{moltransformer,
  title   = {Molecular Transformer: A Model for Uncertainty-Calibrated Chemical Reaction Prediction},
  author  = {Schwaller, Philippe and Laino, Teodoro and Gaudin, Th{\'e}ophile and Bolgar, Peter and Hunter, Christopher A. and Bekas, Costas and Lee, Alpha A.},
  journal = {ACS Central Science},
  volume  = {5},
  number  = {9},
  pages   = {1572--1583},
  year    = {2019},
  doi     = {10.1021/acscentsci.9b00576}
}

@article{reactiont5,
  title   = {ReactionT5: A Pre-Trained Transformer Model for Accurate Chemical Reaction Prediction with Limited Data},
  author  = {Sagawa, Tatsuya and Kojima, Ryosuke},
  journal = {Journal of Cheminformatics},
  volume  = {17},
  pages   = {126},
  year    = {2025},
  doi     = {10.1186/s13321-025-01075-4}
}

@inproceedings{aotstar,
  title     = {{AOT*}: Efficient Synthesis Planning via {LLM}-Empowered {AND}-{OR} Tree Search},
  author    = {Song, Xiaozhuang and Pan, Xuanhao and Zhao, Xinjian and Ye, Hangting and Zhang, Shufei and Tang, Jian and Yu, Tianshu},
  booktitle = {Findings of the Association for Computational Linguistics: ACL 2026},
  pages     = {34727--34758},
  publisher = {Association for Computational Linguistics},
  year      = {2026},
  doi       = {10.18653/v1/2026.findings-acl.1734},
  url       = {https://aclanthology.org/2026.findings-acl.1734/}
}

@inproceedings{llmsynplanner,
  title     = {LLM-Augmented Chemical Synthesis and Design Decision Programs},
  author    = {Wang, Haorui and Guo, Jeff and Kong, Lingkai and Ramprasad, Rampi and Schwaller, Philippe and Du, Yuanqi and Zhang, Chao},
  booktitle = {Proceedings of the 42nd International Conference on Machine Learning},
  series    = {Proceedings of Machine Learning Research},
  volume    = {267},
  pages     = {62980--63001},
  publisher = {PMLR},
  year      = {2025},
  url       = {https://proceedings.mlr.press/v267/wang25ag.html}
}

@inproceedings{selfrefine,
  title     = {Self-Refine: Iterative Refinement with Self-Feedback},
  author    = {Madaan, Aman and Tandon, Niket and Gupta, Prakhar and Hallinan, Skyler and Gao, Luyu and Wiegreffe, Sarah and Alon, Uri and Dziri, Nouha and Prabhumoye, Shrimai and Yang, Yiming and Gupta, Shashank and Majumder, Bodhisattwa Prasad and Hermann, Katherine and Welleck, Sean and Yazdanbakhsh, Amir and Clark, Peter},
  booktitle = {Advances in Neural Information Processing Systems (NeurIPS)},
  volume    = {36},
  year      = {2023},
  doi       = {10.52202/075280-2019},
  url       = {https://proceedings.neurips.cc/paper_files/paper/2023/hash/91edff07232fb1b55a505a9e9f6c0ff3-Abstract-Conference.html}
}

@inproceedings{reflexion,
  title     = {Reflexion: Language Agents with Verbal Reinforcement Learning},
  author    = {Shinn, Noah and Cassano, Federico and Gopinath, Ashwin and Narasimhan, Karthik and Yao, Shunyu},
  booktitle = {Advances in Neural Information Processing Systems (NeurIPS)},
  volume    = {36},
  year      = {2023},
  doi       = {10.52202/075280-0377},
  url       = {https://proceedings.neurips.cc/paper_files/paper/2023/hash/1b44b878bb782e6954cd888628510e90-Abstract-Conference.html}
}

@inproceedings{react,
  title     = {{ReAct}: Synergizing Reasoning and Acting in Language Models},
  author    = {Yao, Shunyu and Zhao, Jeffrey and Yu, Dian and Du, Nan and Shafran, Izhak and Narasimhan, Karthik and Cao, Yuan},
  booktitle = {International Conference on Learning Representations (ICLR)},
  year      = {2023},
  url       = {https://openreview.net/forum?id=WE_vluYUL-X}
}

@inproceedings{treeofthoughts,
  title     = {Tree of Thoughts: Deliberate Problem Solving with Large Language Models},
  author    = {Yao, Shunyu and Yu, Dian and Zhao, Jeffrey and Shafran, Izhak and Griffiths, Thomas L. and Cao, Yuan and Narasimhan, Karthik},
  booktitle = {Advances in Neural Information Processing Systems (NeurIPS)},
  volume    = {36},
  year      = {2023},
  doi       = {10.52202/075280-0517},
  url       = {https://proceedings.neurips.cc/paper_files/paper/2023/hash/271db9922b8d1f4dd7aaef84ed5ac703-Abstract-Conference.html}
}

@inproceedings{rap,
  title     = {Reasoning with Language Model is Planning with World Model},
  author    = {Hao, Shibo and Gu, Yi and Ma, Haodi and Hong, Joshua and Wang, Zhen and Wang, Daisy and Hu, Zhiting},
  booktitle = {Proceedings of the 2023 Conference on Empirical Methods in Natural Language Processing},
  pages     = {8154--8173},
  publisher = {Association for Computational Linguistics},
  year      = {2023},
  doi       = {10.18653/v1/2023.emnlp-main.507},
  url       = {https://aclanthology.org/2023.emnlp-main.507/}
}

@inproceedings{planandsolve,
  title     = {Plan-and-Solve Prompting: Improving Zero-Shot Chain-of-Thought Reasoning by Large Language Models},
  author    = {Wang, Lei and Xu, Wanyu and Lan, Yihuai and Hu, Zhiqiang and Lan, Yunshi and Lee, Roy Ka-Wei and Lim, Ee-Peng},
  booktitle = {Proceedings of the 61st Annual Meeting of the Association for Computational Linguistics (Volume 1: Long Papers)},
  pages     = {2609--2634},
  publisher = {Association for Computational Linguistics},
  year      = {2023},
  doi       = {10.18653/v1/2023.acl-long.147},
  url       = {https://aclanthology.org/2023.acl-long.147/}
}

@inproceedings{lats,
  title     = {Language Agent Tree Search Unifies Reasoning, Acting, and Planning in Language Models},
  author    = {Zhou, Andy and Yan, Kai and Shlapentokh-Rothman, Michal and Wang, Haohan and Wang, Yu-Xiong},
  booktitle = {Proceedings of the 41st International Conference on Machine Learning},
  series    = {Proceedings of Machine Learning Research},
  volume    = {235},
  pages     = {62138--62160},
  publisher = {PMLR},
  year      = {2024},
  url       = {https://proceedings.mlr.press/v235/zhou24r.html}
}

@article{voyager,
  title   = {{Voyager}: An Open-Ended Embodied Agent with Large Language Models},
  author  = {Wang, Guanzhi and Xie, Yuqi and Jiang, Yunfan and Mandlekar, Ajay and Xiao, Chaowei and Zhu, Yuke and Fan, Linxi and Anandkumar, Anima},
  journal = {Transactions on Machine Learning Research},
  year    = {2024},
  url     = {https://openreview.net/forum?id=ehfRiF0R3a}
}

@inproceedings{llmplanningabilities,
  title     = {On the Planning Abilities of Large Language Models: A Critical Investigation},
  author    = {Valmeekam, Karthik and Marquez, Matthew and Sreedharan, Sarath and Kambhampati, Subbarao},
  booktitle = {Advances in Neural Information Processing Systems (NeurIPS)},
  volume    = {36},
  year      = {2023},
  doi       = {10.52202/075280-3320},
  url       = {https://proceedings.neurips.cc/paper_files/paper/2023/hash/efb2072a358cefb75886a315a6fcf880-Abstract-Conference.html}
}

@inproceedings{llmmodulo,
  title     = {Position: {LLM}s Can't Plan, But Can Help Planning in {LLM}-Modulo Frameworks},
  author    = {Kambhampati, Subbarao and Valmeekam, Karthik and Guan, Lin and Verma, Mudit and Stechly, Kaya and Bhambri, Siddhant and Saldyt, Lucas Paul and Murthy, Anil B.},
  booktitle = {Proceedings of the 41st International Conference on Machine Learning},
  series    = {Proceedings of Machine Learning Research},
  volume    = {235},
  pages     = {22895--22907},
  publisher = {PMLR},
  year      = {2024},
  url       = {https://proceedings.mlr.press/v235/kambhampati24a.html}
}

@inproceedings{planstability,
  title     = {Plan Stability: Replanning versus Plan Repair},
  author    = {Fox, Maria and Gerevini, Alfonso and Long, Derek and Serina, Ivan},
  booktitle = {Proceedings of the Sixteenth International Conference on Automated Planning and Scheduling (ICAPS)},
  pages     = {212--221},
  year      = {2006},
  url       = {https://cdn.aaai.org/ICAPS/2006/ICAPS06-022.pdf}
}

@inproceedings{codet,
  title     = {CodeT: Code Generation with Generated Tests},
  author    = {Chen, Bei and Zhang, Fengji and Nguyen, Anh and Zan, Daoguang and Lin, Zeqi and Lou, Jian-Guang and Chen, Weizhu},
  booktitle = {International Conference on Learning Representations (ICLR)},
  year      = {2023},
  url       = {https://openreview.net/forum?id=ktrw68Cmu9c}
}

@inproceedings{selfdebug,
  title     = {Teaching Large Language Models to Self-Debug},
  author    = {Chen, Xinyun and Lin, Maxwell and Sch{\"a}rli, Nathanael and Zhou, Denny},
  booktitle = {International Conference on Learning Representations (ICLR)},
  year      = {2024},
  url       = {https://openreview.net/forum?id=KuPixIqPiq}
}

@article{localretro,
  title   = {Deep Retrosynthetic Reaction Prediction using Local Reactivity and Global Attention},
  author  = {Chen, Shuan and Jung, Yousung},
  journal = {JACS Au},
  volume  = {1},
  number  = {10},
  pages   = {1612--1620},
  year    = {2021},
  doi     = {10.1021/jacsau.1c00246}
}

@article{localtransform,
  title   = {A Generalized-Template-Based Graph Neural Network for Accurate Organic Reactivity Prediction},
  author  = {Chen, Shuan and Jung, Yousung},
  journal = {Nature Machine Intelligence},
  volume  = {4},
  pages   = {772--780},
  year    = {2022},
  doi     = {10.1038/s42256-022-00526-z}
}

@misc{pistachio,
  title        = {Pistachio Reaction Dataset},
  author       = {{NextMove Software}},
  howpublished = {\url{https://www.nextmovesoftware.com/pistachio.html}},
  note         = {Commercial reaction dataset; accessed July 23, 2026},
  year         = {2026}
}

@article{deepretro,
  title   = {{DeepRetro} Discovers Retrosynthetic Pathways through Iterative Large Language Model Reasoning},
  author  = {Sathyanarayana, Shreyas Vinaya and Hiremath, Sharanabasava D. and Shah, Rahil Kirankumar and Panda, Rishikesh and Jana, Rahul and Singh, Riya and Irfan, Rida and Murali, Ashwin and Ramsundar, Bharath},
  journal = {Scientific Reports},
  volume  = {16},
  pages   = {8448},
  year    = {2026},
  doi     = {10.1038/s41598-026-38821-z}
}

@article{chemreasoning,
  title   = {Chemical Reasoning in {LLMs} Unlocks Strategy-Aware Synthesis Planning and Reaction Mechanism Elucidation},
  author  = {Bran, Andres M. and Neukomm, Th{\'e}o A. and Armstrong, Daniel P. and Jon{\v c}ev, Zlatko and Schwaller, Philippe},
  journal = {Matter},
  volume  = {9},
  number  = {5},
  pages   = {102812},
  year    = {2026},
  doi     = {10.1016/j.matt.2026.102812}
}

@article{chemcrow,
  title   = {Augmenting Large Language Models with Chemistry Tools},
  author  = {Bran, Andres M. and Cox, Sam and Schilter, Oliver and Baldassari, Carlo and White, Andrew D. and Schwaller, Philippe},
  journal = {Nature Machine Intelligence},
  volume  = {6},
  pages   = {525--535},
  year    = {2024},
  doi     = {10.1038/s42256-024-00832-8}
}

@article{coscientist,
  title   = {Autonomous Chemical Research with Large Language Models},
  author  = {Boiko, Daniil A. and MacKnight, Robert and Kline, Ben and Gomes, Gabe},
  journal = {Nature},
  volume  = {624},
  pages   = {570--578},
  year    = {2023},
  doi     = {10.1038/s41586-023-06792-0}
}

@misc{retrodfmr,
  title  = {Reasoning-Driven Retrosynthesis Prediction with Large Language Models via Reinforcement Learning},
  author = {Zhang, Situo and Li, Hanqi and Chen, Lu and Zhao, Zihan and Lin, Xuanze and Zhu, Zichen and Chen, Bo and Chen, Xin and Yu, Kai},
  year   = {2025},
  note   = {arXiv:2507.17448},
  url    = {https://arxiv.org/abs/2507.17448}
}

@inproceedings{retroexpert,
  title     = {{Retro-Expert}: Collaborative Reasoning for Interpretable Retrosynthesis},
  author    = {Li, Xinyi and Wang, Sai and Lin, Yutian and Wu, Yu},
  booktitle = {Proceedings of the 43rd International Conference on Machine Learning},
  series    = {Proceedings of Machine Learning Research},
  volume    = {306},
  publisher = {PMLR},
  year      = {2026},
  url       = {https://arxiv.org/abs/2508.10967}
}

@article{directmultistep,
  title   = {{DirectMultiStep}: Direct Route Generation for Multistep Retrosynthesis},
  author  = {Shee, Yu and Morgunov, Anton and Li, Haote and Batista, Victor S.},
  journal = {Journal of Chemical Information and Modeling},
  volume  = {65},
  number  = {8},
  pages   = {3903--3914},
  year    = {2025},
  doi     = {10.1021/acs.jcim.4c01982}
}

@inproceedings{fusionretro,
  title     = {{FusionRetro}: Molecule Representation Fusion via In-Context Learning for Retrosynthetic Planning},
  author    = {Liu, Songtao and Tu, Zhengkai and Xu, Minkai and Zhang, Zuobai and Lin, Lu and Ying, Rex and Tang, Jian and Zhao, Peilin and Wu, Dinghao},
  booktitle = {Proceedings of the 40th International Conference on Machine Learning},
  series    = {Proceedings of Machine Learning Research},
  volume    = {202},
  pages     = {22028--22041},
  publisher = {PMLR},
  year      = {2023},
  url       = {https://proceedings.mlr.press/v202/liu23ah.html}
}

@inproceedings{retrobridge,
  title     = {{RetroBridge}: Modeling Retrosynthesis with Markov Bridges},
  author    = {Igashov, Ilia and Schneuing, Arne and Segler, Marwin and Bronstein, Michael M. and Correia, Bruno},
  booktitle = {International Conference on Learning Representations (ICLR)},
  year      = {2024},
  url       = {https://openreview.net/forum?id=770DetV8He}
}

@inproceedings{retrogfn,
  title     = {{RetroGFN}: Diverse and Feasible Retrosynthesis using {GFlowNets}},
  author    = {Gai{\'n}ski, Piotr and Koziarski, Micha{\l} and Maziarz, Krzysztof and Segler, Marwin and Tabor, Jacek and {\'S}mieja, Marek},
  booktitle = {ICLR 2024 Workshop on Generative and Experimental Perspectives for Biomolecular Design},
  year      = {2024},
  note      = {arXiv:2406.18739},
  url       = {https://openreview.net/forum?id=Hy2pYcXfyl}
}

@inproceedings{retrosynflow,
  title     = {{Retro SynFlow}: Discrete Flow-Matching for Accurate and Diverse Single-Step Retrosynthesis},
  author    = {Yadav, Robin and Yan, Qi and Wolf, Guy and Bose, Joey and Liao, Renjie},
  booktitle = {Advances in Neural Information Processing Systems (NeurIPS)},
  volume    = {38},
  year      = {2025},
  url       = {https://proceedings.neurips.cc/paper_files/paper/2025/hash/4f86833d5cc98ec32e470ef1c8cb82e3-Abstract-Conference.html}
}

@article{editretro,
  title   = {Retrosynthesis Prediction with an Iterative String Editing Model},
  author  = {Han, Yuqiang and Xu, Xiaoyang and Hsieh, Chang-Yu and Ding, Keyan and Xu, Hongxia and Xu, Renjun and Hou, Tingjun and Zhang, Qiang and Chen, Huajun},
  journal = {Nature Communications},
  volume  = {15},
  pages   = {6404},
  year    = {2024},
  doi     = {10.1038/s41467-024-50617-1}
}

@article{syntheseus,
  title   = {Re-evaluating Retrosynthesis Algorithms with {Syntheseus}},
  author  = {Maziarz, Krzysztof and Tripp, Austin and Liu, Guoqing and Stanley, Megan and Xie, Shufang and Gai{\'n}ski, Piotr and Seidl, Philipp and Segler, Marwin H. S.},
  journal = {Faraday Discussions},
  volume  = {256},
  pages   = {568--586},
  year    = {2025},
  doi     = {10.1039/D4FD00093E}
}

@inproceedings{retrostarplus,
  title     = {Self-Improved Retrosynthetic Planning},
  author    = {Kim, Junsu and Ahn, Sungsoo and Lee, Hankook and Shin, Jinwoo},
  booktitle = {Proceedings of the 38th International Conference on Machine Learning},
  series    = {Proceedings of Machine Learning Research},
  volume    = {139},
  pages     = {5486--5495},
  publisher = {PMLR},
  year      = {2021},
  url       = {https://proceedings.mlr.press/v139/kim21b.html}
}

@inproceedings{pdvn,
  title     = {Retrosynthetic Planning with Dual Value Networks},
  author    = {Liu, Guoqing and Xue, Di and Xie, Shufang and Xia, Yingce and Tripp, Austin and Maziarz, Krzysztof and Segler, Marwin and Qin, Tao and Zhang, Zongzhang and Liu, Tie-Yan},
  booktitle = {Proceedings of the 40th International Conference on Machine Learning},
  series    = {Proceedings of Machine Learning Research},
  volume    = {202},
  pages     = {22266--22276},
  publisher = {PMLR},
  year      = {2023},
  url       = {https://proceedings.mlr.press/v202/liu23as.html}
}

@inproceedings{interretro,
  title     = {Retrosynthesis Planning via Worst-Path Policy Optimisation in Tree-Structured {MDP}s},
  author    = {Wang, Mianchu and Montana, Giovanni},
  booktitle = {Advances in Neural Information Processing Systems (NeurIPS)},
  volume    = {38},
  year      = {2025},
  url       = {https://proceedings.neurips.cc/paper_files/paper/2025/hash/bfe7998398779dde03cad7a73b1f81b6-Abstract-Conference.html}
}

@inproceedings{retrograph,
  title     = {{RetroGraph}: Retrosynthetic Planning with Graph Search},
  author    = {Xie, Shufang and Yan, Rui and Han, Peng and Xia, Yingce and Wu, Lijun and Guo, Chenjuan and Yang, Bin and Qin, Tao},
  booktitle = {Proceedings of the 28th ACM SIGKDD Conference on Knowledge Discovery and Data Mining},
  pages     = {2120--2129},
  publisher = {ACM},
  year      = {2022},
  doi       = {10.1145/3534678.3539446}
}

@misc{emolecules,
  title        = {{eMolecules} Building-Block Catalog},
  author       = {{eMolecules, Inc.}},
  howpublished = {\url{https://www.emolecules.com}},
  note         = {2021 data snapshot used in this study},
  year         = {2021}
}

@article{graph2edits,
  title   = {Retrosynthesis prediction using an end-to-end graph generative architecture for molecular graph editing},
  author  = {Zhong, Weihe and Yang, Ziduo and Chen, Calvin Yu-Chian},
  journal = {Nature Communications},
  volume  = {14},
  number  = {1},
  pages   = {3009},
  year    = {2023},
  doi     = {10.1038/s41467-023-38851-5}
}

@article{chemformer,
  title   = {Chemformer: a pre-trained transformer for computational chemistry},
  author  = {Irwin, Ross and Dimitriadis, Spyridon and He, Jiazhen and Bjerrum, Esben Jannik},
  journal = {Machine Learning: Science and Technology},
  volume  = {3},
  number  = {1},
  pages   = {015022},
  year    = {2022},
  doi     = {10.1088/2632-2153/ac3ffb}
}

@article{megan,
  title   = {Molecule Edit Graph Attention Network: Modeling Chemical Reactions as Sequences of Graph Edits},
  author  = {Sacha, Miko{\l}aj and B{\l}a{\.z}, Miko{\l}aj and Byrski, Piotr and D{\k a}browski-Tuma{\'n}ski, Pawe{\l} and Chromi{\'n}ski, Miko{\l}aj and Loska, Rafa{\l} and W{\l}odarczyk-Pruszy{\'n}ski, Pawe{\l} and Jastrz{\k e}bski, Stanis{\l}aw},
  journal = {Journal of Chemical Information and Modeling},
  volume  = {61},
  number  = {7},
  pages   = {3273--3284},
  year    = {2021},
  doi     = {10.1021/acs.jcim.1c00537}
}

@inproceedings{retroknn,
  title     = {Retrosynthesis Prediction with Local Template Retrieval},
  author    = {Xie, Shufang and Yan, Rui and Guo, Junliang and Xia, Yingce and Wu, Lijun and Qin, Tao},
  booktitle = {Proceedings of the AAAI Conference on Artificial Intelligence},
  volume    = {37},
  pages     = {5330--5338},
  year      = {2023},
  doi       = {10.1609/aaai.v37i4.25664}
}

@inproceedings{chemllmbench,
  title     = {What Can Large Language Models Do in Chemistry? A Comprehensive Benchmark on Eight Tasks},
  author    = {Guo, Taicheng and Guo, Kehan and Nan, Bozhao and Liang, Zhenwen and Guo, Zhichun and Chawla, Nitesh V. and Wiest, Olaf and Zhang, Xiangliang},
  booktitle = {Advances in Neural Information Processing Systems},
  volume    = {36},
  year      = {2023},
  url       = {https://proceedings.neurips.cc/paper_files/paper/2023/hash/bbb330189ce02be00cf7346167028ab1-Abstract-Datasets_and_Benchmarks.html}
}

@inproceedings{chemcensor,
  title     = {When Single Answer Is Not Enough: Rethinking Single-Step Retrosynthesis Benchmarks for {LLMs}},
  author    = {Zagribelnyy, Bogdan and Ilin, Ivan and Kuznetsov, Maksim and Bondarev, Nikita and Reymond, Mathieu and Schutski, Roman and MacDougall, Thomas and Shayakhmetov, Rim and Miftakhutdinov, Zulfat and Mizera, Mikolaj and Aladinskiy, Vladimir and Aliper, Alex and Zhavoronkov, Alex},
  booktitle = {Proceedings of the 43rd International Conference on Machine Learning},
  series    = {Proceedings of Machine Learning Research},
  volume    = {306},
  publisher = {PMLR},
  year      = {2026},
  url       = {https://icml.cc/virtual/2026/poster/65783}
}

@inproceedings{retrorchestrator,
  title     = {{RetrOrchestrator}: A Multi-Step Retrosynthesis Agent Dynamically Orchestrating Single-Step Transition Models},
  author    = {Liao, Chang and Yuan, Luotian and Ke, Yiping and Wei, Ying},
  booktitle = {Proceedings of the 43rd International Conference on Machine Learning},
  series    = {Proceedings of Machine Learning Research},
  volume    = {306},
  publisher = {PMLR},
  year      = {2026},
  url       = {https://openreview.net/forum?id=p6gN6f8pdy}
}

@article{caspCorey,
  author  = {Corey, E. J. and Long, Alan K. and Rubenstein, Stewart D.},
  title   = {Computer-Assisted Analysis in Organic Synthesis},
  journal = {Science},
  volume  = {228},
  number  = {4698},
  pages   = {408--418},
  year    = {1985},
  doi     = {10.1126/science.3838594}
}

\end{document}